%% file: full_paper.tex
\documentclass[conference]{IEEEtran}
\IEEEoverridecommandlockouts
\usepackage{times}
\usepackage[numbers]{natbib}
\usepackage{multicol}
\usepackage{graphicx}
\newcommand{\searchfig}[3][]{\leavevmode\begingroup\setbox0=\hbox{\includegraphics[#1]{#2}}\setlength{\fboxsep}{0pt}\rlap{\colorbox{white}{\usebox0}}\includegraphics[width=\wd0,height=\ht0]{#3}\endgroup}
\usepackage{xcolor}
\usepackage{tikz}
\usetikzlibrary{arrows.meta}
\usepackage{booktabs}
\makeatletter\providecommand\captionof[1]{\def\@captype{#1}\caption}\makeatother
\usepackage{colortbl}
\definecolor{tabgrey}{gray}{0.92}
\definecolor{tabwarm}{RGB}{253,236,218}
\usepackage{amsmath,amssymb}
\usepackage[bookmarks=true]{hyperref}
\hypersetup{colorlinks=true,linkcolor=black,citecolor=black,urlcolor=black}
\definecolor{bubblegum}{HTML}{FF4F8B}
\definecolor{tangerine}{HTML}{FF8A1F}
\definecolor{sky}{HTML}{2E8FFF}
\definecolor{grape}{HTML}{8B5CF6}
\definecolor{frog}{HTML}{2FAE52}
\definecolor{sunny}{HTML}{FFC820}
\definecolor{ink}{HTML}{1F1B2E}
\definecolor{ink2}{HTML}{6B6678}
\DeclareRobustCommand{\cofirst}{{\color{tangerine}\scalebox{1.35}{$\bullet$}}}
\newcommand{\rolevoi}{\textsc{Role-VOI}}
\newcommand{\roleeig}{\textsc{Role-EIG}}
\newcommand{\oracle}{\textsc{Oracle}}
\newcommand{\random}{\textsc{Random}}

\newcommand{\agentic}{\textsc{Ask-the-VLM}}

\newcommand{\drafttext}[1]{#1}

\begin{document}

%\title{A Robot's First Day on the Job:\\Role-Conditioned Exploration and Specialization for Decision Making in an Unfamiliar Environment}
\title{Not Your Average Joe: \\Role-Guided Robot Acclimation at Deployment}
%\title{A Robot's First Day on the Job: \\Role-Guided Acclimation at Deployment}
\author{
\IEEEauthorblockN{
Jadelynn Dao\textsuperscript{1,\cofirst},
Milan Ganai\textsuperscript{1,\cofirst},
Yasmina Abukhadra\textsuperscript{1},
Mozhgan Nasr Azadani\textsuperscript{2},
\\[3pt]
Clark Barrett\textsuperscript{1},
Jiajun Wu\textsuperscript{1},
Marco Pavone\textsuperscript{1,3}
}
\IEEEauthorblockA{
\textsuperscript{1}Stanford University
\quad
\textsuperscript{2}University of Waterloo
\quad
\textsuperscript{3}NVIDIA
}
\thanks{\cofirst\ Equal contribution.\protect\newline
Correspondence to: \texttt{\{jadelynn,mganai\}@cs.stanford.edu}.}
}
%\author{Author Names Omitted for Anonymous Review. Paper-ID 133}
% the hero figure is set inside the title area so that it sits on the first page
\makeatletter
\IEEEaftertitletext{\vspace{-1.6\baselineskip}\begin{center}\searchfig[width=\textwidth]{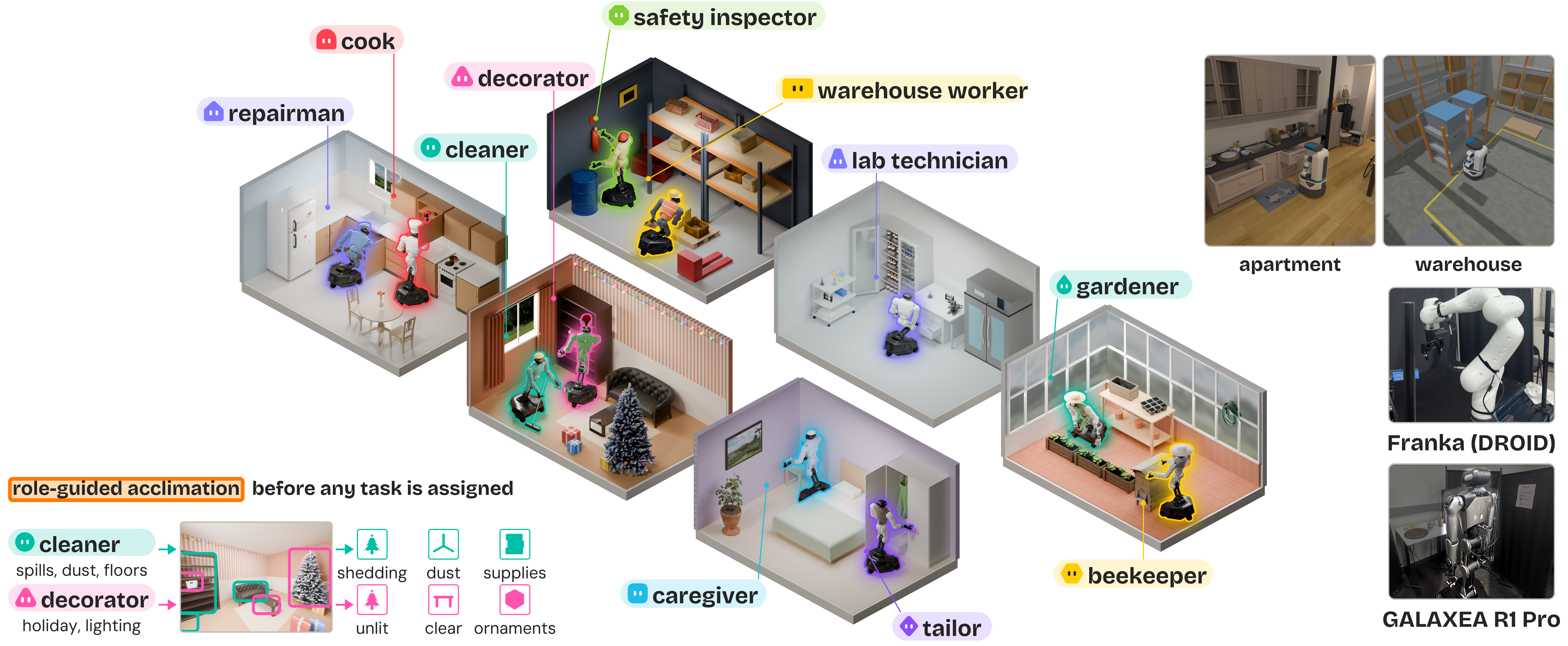}{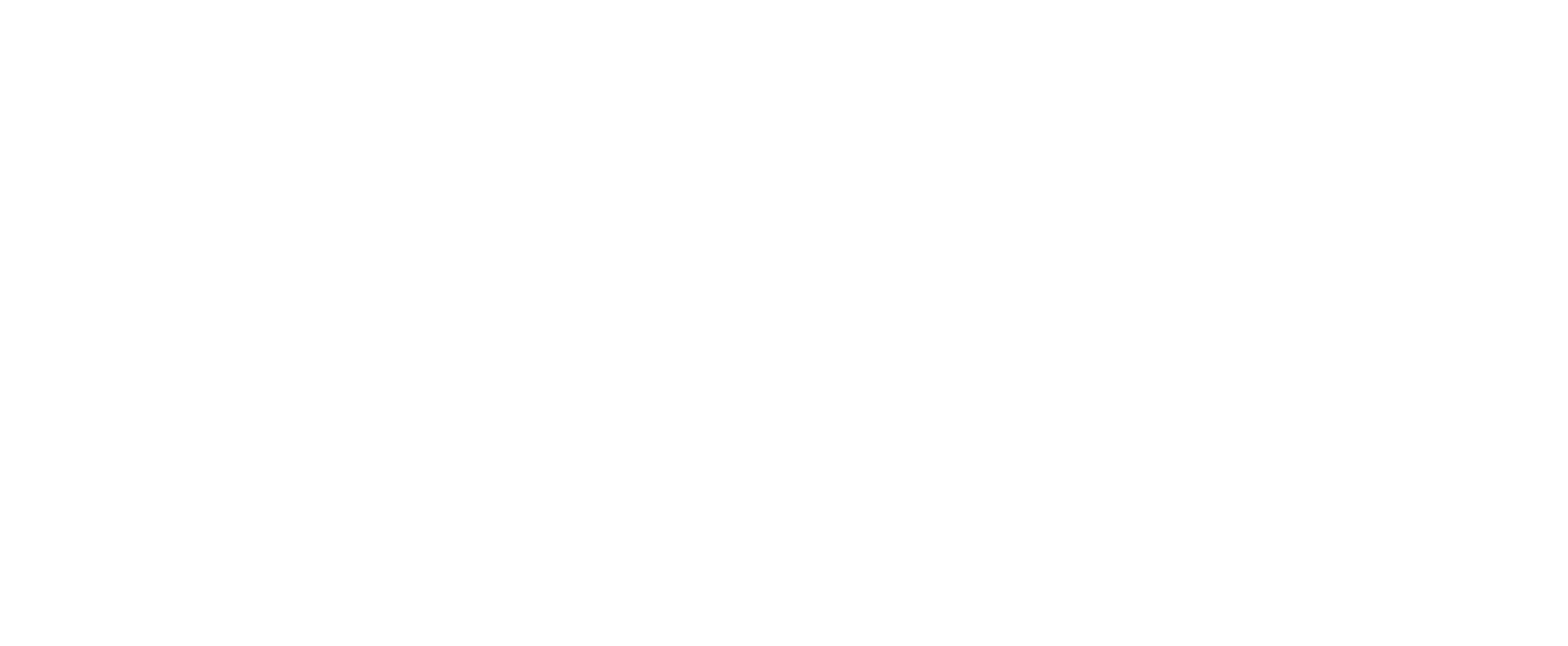}\end{center}\refstepcounter{figure}\label{fig:hero}\@makecaption{\figurename~\thefigure}{
\textbf{Role-guided acclimation at deployment.} Generalist robots are actively being deployed in diverse, previously unseen environments with different responsibilities. We introduce \textit{acclimation} as a stage of budgeted exploration before any task is assigned, in which a robot uses a coarse description of its role to decide where to explore and what knowledge to retain. In the same living room (lower left), a cleaner may look for dust and cleaning supplies, while a decorator may inspect lighting and ornaments. We evaluate how the knowledge acquired during acclimation supports future tasks across simulated environments, Franka DROID, and GALAXEA R1 Pro platforms (right).
%\textbf{\drafttext{Not a generalist on the job.}} Generalist robots are deployed across diverse applications and previously unseen environments. Before tasks are assigned, a coarse role description can inform a robot where to explore and what to remember: a cleaner and a decorator in the same living room (lower left) prioritize different places to inspect and facts to retain. We evaluate this in various simulation environments and on physical robots (right).
}\vspace{0.4\baselineskip}}
\makeatother
\maketitle
\thispagestyle{plain}\pagestyle{plain}

\begin{abstract}
\drafttext{Generalist robot policies transfer skills across environments, but effective deployment requires site-specific knowledge, such as where things are kept, that can only be acquired by physically exploring the site. Exploration before any task is given is typically task-agnostic and aims at coverage, which spends a limited budget on knowledge no future decision will use. We propose to condition this pre-task exploration, a stage we call \textit{acclimation}, on coarse prior knowledge of the decisions the robot will face. Even information as generic as the robot's role suffices: a foundation model turns it into a prior over the object categories future tasks will involve, and a value-of-information objective under this prior decides which places to inspect and which experiences to retain to specialize the embodied planner, with the skill policy unchanged. Across about 440,000 simulated task evaluations and 255 real-world trials on a Franka DROID arm and a GALAXEA R1 Pro, conditioning on anticipated decisions yields its largest gains exactly when budgets are tight, nearly tripling task success over coverage-based exploration at the smallest warehouse budget and approaching exploration that knows the future tasks. Our findings suggest that coarse information about anticipated decisions is an effective and inexpensive way to specialize exploration to a deployment.}

\end{abstract}

\IEEEpeerreviewmaketitle

\begin{figure*}[t]
\centering
\searchfig[width=\textwidth]{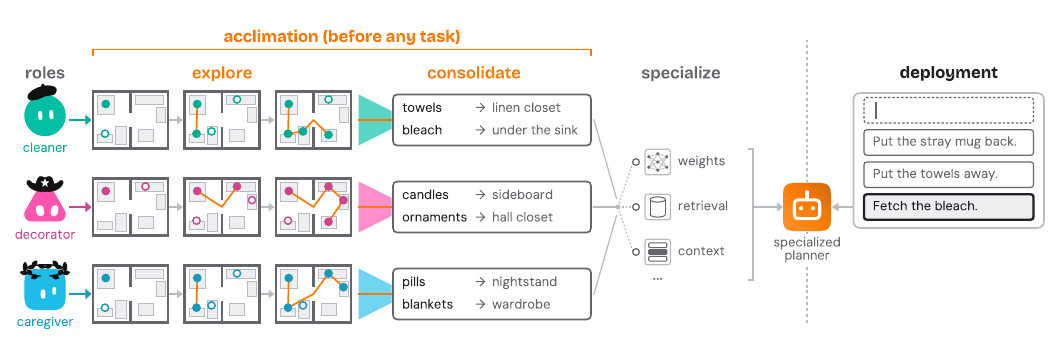}{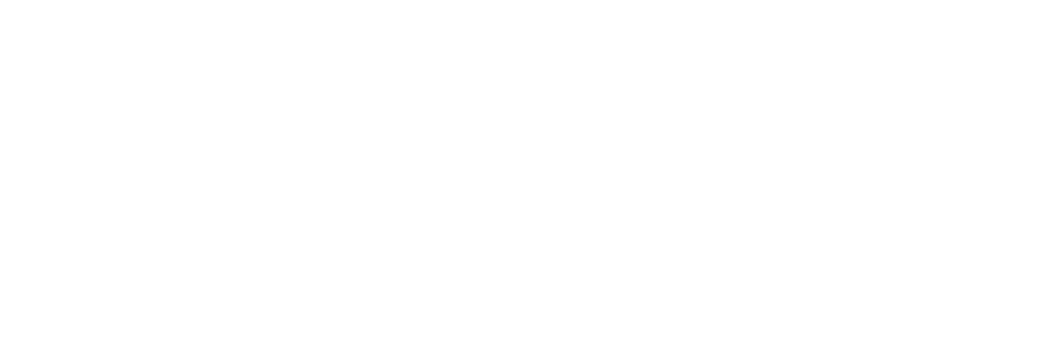}
\caption{\textbf{Acclimation.} Before receiving any tasks, the robot explores its environment under a limited budget, guided by its intended role. It then consolidates the acquired knowledge and incorporates it into its planner through mechanisms such as in-context learning, KV cache injection, or parameter updates. Robots assigned different roles at the same site thus acquire distinct site-specific knowledge and specialize their planner models accordingly.}
\label{fig:pipeline}
\end{figure*}

\section{Introduction}
Generalist robots increasingly combine transferable skill policies with high-level planners to perform diverse tasks in unstructured environments. In these settings, effective planning often depends on knowledge specific to the deployment environment, such as where objects are stored, which items are misplaced, and how workspaces are organized. Such knowledge cannot generally be anticipated during pretraining and is often unavailable at deployment. This raises a fundamental question: how can a generalist robot efficiently acquire and internalize the site-specific knowledge necessary to make informed decisions in an unfamiliar environment, without modifying its underlying skill policy?

Acquiring site-specific knowledge requires physical interaction with the environment. Discovering the contents of a cupboard, for example, takes time and physical effort, making exhaustive exploration rarely practical. Specializing from demonstrations~\cite{wu2023tidybot} assumes knowledge of downstream tasks, while exploring for scene representation~\cite{gu2024conceptgraphs} may acquire knowledge irrelevant to future decisions. Recent work on language agents~\cite{ye2026look,samuel2026studying} investigates exploration before tasks are specified. For embodied agents, however, the cost of physical interaction makes it particularly important to be selective about what information to acquire. We introduce \emph{acclimation} as a distinct deployment-time stage in which a robot selectively explores an unfamiliar environment under a limited budget and consolidates the acquired knowledge to specialize its planner for future, unseen tasks (Fig.~\ref{fig:pipeline}).

\drafttext{Although downstream tasks are unknown at deployment, the kinds of decisions a robot will face are often predictable from very little information. We condition exploration on such coarse information about anticipated decisions. Here we instantiate it with the robot's role (e.g., \emph{cook}), from which a foundation model derives an \emph{intent prior} over the object categories future tasks will involve, alongside a \emph{generalist prior} over where such objects are typically found~\cite{zhou2023esc}. The intent prior sets the value of information~\cite{lindley1956measure,howard1966information} of each possible inspection, directing both what to explore and what to retain, while the generalist prior initializes a belief over the site's conventions that inspections refine. The robot therefore explores not for coverage but for the knowledge its future decisions will draw on.}

\drafttext{\textbf{Contributions.}
(1)~We formulate pre-task exploration as decision-conditioned: before any task is given, the robot explores and consolidates for the knowledge its future decisions will require, specified only through a coarse prior over those decisions, and specializes its embodied planner without modifying its skill policy (Sec.~\ref{sec:problem}).
(2)~We develop acclimation, which combines a prior over anticipated decisions with a generalist prior over storage locations in a belief grounded by inspection, and uses a decision-weighted value of information to select which places to inspect and which experiences to retain. Information as coarse as the robot's role, turned into such a prior by a foundation model, is sufficient (Sec.~\ref{sec:method}).
(3)~We show that conditioning on anticipated decisions specializes exploration most where task-agnostic exploration fails. Under small inspection budgets it nearly triples task success over coverage-based exploration and approaches exploration that knows the future tasks; under small memory budgets it reaches with four experiences the success that certainty-based selection needs eight to reach. The gain vanishes when the prior is wrong or the budget covers the site, and carries across nine planner specialization mechanisms, a physically simulated house, and two physical robots (Sec.~\ref{sec:setup}--\ref{sec:results}).

We evaluate acclimation in four simulated settings, homes, a warehouse, ReplicaCAD apartments, and a physically simulated BEHAVIOR-1K house, and on two physical robots, a Franka DROID arm and a GALAXEA R1 Pro. Across them, coarse information about anticipated decisions is enough to turn exploration from coverage into targeted search: inspections go to the places that hold what future tasks will ask about, and memory keeps the facts those tasks will rely on. The benefit is largest exactly when exploration is most constrained, with small inspection budgets in large sites and small memories, and fades as the budget approaches full coverage. A coarse prior recovers most of the value of knowing the tasks in advance, and the gains persist across planner specialization mechanisms and carry into physical execution. Taken together, our findings establish decision-conditioned acclimation as an effective means of bridging the gap between transferable robot capabilities and the specific demands of a deployment environment.}

\section{Related Work}
\textbf{Goal-driven exploration.} Selecting observations by expected informativeness~\cite{lindley1956measure,howard1966information} underlies active perception~\cite{bajcsy1988active} and information-gain mapping~\cite{stachniss2005information}. While these methods often prioritize coverage or uncertainty reduction, task-sufficient active perception~\cite{barros2026make}, task-relevant exploration~\cite{nagami2026vista}, semantic exploration for object navigation~\cite{chaplot2020object,yokoyama2024vlfm}, exploration for embodied question answering~\cite{ren2024explore}, and object search with placement priors~\cite{zhou2023esc,kollar2009utilizing,aydemir2013active,wong2013manipulation} guide exploration toward a specified task. Our proposed stage of acclimation rather guides exploration toward a distribution of future, unspecified tasks.

\textbf{Pre-task exploration.} Recent work on explore-then-act~\cite{ye2026look}, test-time dynamics grounding~\cite{chen2026test}, reward-free world-knowledge exploration~\cite{zhang2026training}, and environment preprocessing~\cite{samuel2026studying} investigates how language agents can acquire knowledge before receiving tasks. In robotics, exploration ahead of tasks has built maps, world models and queryable scene representations~\cite{chaplot2020learning,sekar2020planning,mendonca2021discovering,chen2023nlmap}, and the cost of physical interaction makes selective exploration particularly important. Acclimation leverages a prior over anticipated future tasks to prioritize these interactions.

\drafttext{\textbf{Preparing for unknown tasks.} Exploration before tasks are given has largely been task-agnostic: agents learn to cover an environment or to reduce uncertainty everywhere, so that what they gather serves whatever tasks follow~\cite{pathak2017curiosity,ramakrishnan2021exploration,parisi2021interesting,sekar2020planning}. Under a limited budget, such exploration spends most of its effort on knowledge no future decision uses. Task-driven search instead uses commonsense priors to find a specified target~\cite{zhou2023esc,dorbala2024cat}, but requires the task to be known. Anticipatory planning reasons over a distribution of future tasks before any is assigned~\cite{dhakal2023anticipatory}, to rearrange the environment rather than to learn about it. Acclimation sits between these: it explores before tasks are given, but conditions exploration on a coarse prior over the decisions to come.}

\drafttext{\textbf{Embodied planners.} We follow the common division between a language-model planner and a library of skills~\cite{ahn2022saycan,huang2022inner,liang2023code}. Recent work improves such planners by deciding when and where to spend test-time reasoning~\cite{dao2026direct} and by self-supervised training of reasoning that predicts actions~\cite{ganai2026bootstrapping}. Acclimation is complementary: it leaves the planner's reasoning unchanged and supplies the site-specific knowledge it plans with.}

\textbf{Personalization and data-efficient learning.} Foundation models can be specialized to new contexts through in-context learning~\cite{brown2020language}, retrieval~\cite{lewis2020retrieval}, parameter-efficient adaptation~\cite{hu2022lora,lester2021power}, training on synthesized study material~\cite{lin2025activereading}, test-time training~\cite{sun2020test}, and learned KV caches~\cite{eyuboglu2026cartridges}. In robotics, personalization has focused on adapting behavior to user preferences~\cite{wu2023tidybot}, while environment exploration has focused on building scene representations and episodic memories~\cite{gu2024conceptgraphs}. Complementary work investigates which experiences to retain and retrieve~\cite{packer2023memgpt,zhou2026just,park2023generative,sarch2023helper,wang2023voyager}, and lifelong robot learning studies how knowledge accumulates across tasks~\cite{thrun1995lifelong,liu2023libero}. We investigate a different form of personalization: data-efficient specialization of generalist robot planners to unfamiliar environments, where \drafttext{a coarse prior over anticipated decisions} guides both knowledge acquisition and consolidation without modifying the underlying skill policy.

\section{Problem Formulation}
\label{sec:problem}

We consider a generalist robot deployed in an unfamiliar environment with a transferable skill policy, a high-level planner, and a coarse description of its intended role. Without knowing its future tasks, the robot must use a limited exploration budget to acquire and internalize site-specific knowledge, and improve downstream task performance.

A site has a set of storage locations $\mathcal{F}$ and a set of object categories $\mathcal{T}$. An unknown storage convention assigns each category $t$ a location $f_t^\star\in\mathcal{F}$. Storage labels provide potentially unreliable information about these conventions, and individual objects may be misplaced. Successful task planning therefore depends on knowledge of both the site's conventions and exceptions to them.

We leverage two complementary sources of prior information. An \emph{intent prior} $\pi$ approximates the unknown distribution $p^\star$ over future tasks. From this prior, we define $w_\pi(t)$ as the probability that a future task requires knowledge of where object category $t$ is stored. A \emph{generalist prior} $\pi_t(f)$ describes the probability that objects of category $t$ are typically stored at location $f$. These priors capture what knowledge is likely to be useful and where it can likely be acquired, respectively.

Using these two priors and a budget of $B$ inspections, the robot selectively explores its environment and consolidates what it learns to specialize its planner to that site. We denote the resulting acquired site-specific memory by $S$, which may take the form of in-context examples, retrieval-based memory, or adapted model weights.

The objective of acclimation is to obtain $S$ that maximizes expected planning success on future, unseen tasks,
\begin{equation}
\mathrm{success}(S)=
\mathbb{E}_{\tau\sim p^\star}
\left[\mathbf{1}[\mathrm{plan}(S,\tau)\ \mathrm{solves}\ \tau]\right],
\end{equation}
subject to the inspection budget and without modifying the underlying skill policy.

\textbf{Tasks and success.} Downstream requests come from four families: \emph{fetch} an item of a given category, \emph{put away} a newly arrived item, \emph{put back} an item found out of place, and, in the apartment, \emph{pack} the items an occasion requires. Each role specifies a mixture over these families and over the object categories they involve, and each deployment draws 24 requests from it. A plan is correct if it uses the correct storage location, or for a put-back request the location where the misplaced item was found. Because a planner can often guess common conventions without any site-specific knowledge, we report \emph{attributable success}: a request counts only if the plan is correct and the acquired memory states the fact the plan relies on, namely the category's storage location or, for a put-back request, the recorded exception.

\section{Method}
\label{sec:method}

\textbf{Priors.} We leverage foundation models to elicit two complementary priors that inform what knowledge the robot should acquire and where it might acquire it. Given a coarse role description, we estimate an intent weight $w_\pi(t)\in[0,1]$ for each object category $t\in\mathcal{T}$, representing the likelihood that future tasks will require knowledge of its storage location. Independently, we elicit a generalist prior $\pi_t(f)$ over candidate storage locations $f\in\mathcal{F}$ for each category. The elicitation prompts are provided in Appendix~\ref{app:prompts}.

\drafttext{The role is one instance of coarse information about anticipated decisions; any source that yields intent weights over categories can take its place without changing the rest of the method.}

\drafttext{\textbf{Grounding priors through exploration.} The generalist prior describes how sites are typically organized, not how this site is organized. We therefore treat the site's storage conventions as latent and maintain a belief $q(f\mid t)$ over the storage location of each category $t$, factored across categories and initialized from $\pi_t(f)$. Inspections do not reveal conventions directly: they reveal individual objects, any of which may have been misplaced, so each observation is noisy evidence about its category's convention. After inspections with outcomes $o_{1:i}$, the belief is the posterior
\begin{equation}
q(f\mid t)\propto \pi_t(f)\prod_{j=1}^{i}p(o_j\mid f,t),
\label{eq:belief}
\end{equation}
obtained by the standard recursive Bayesian update~\cite{thrun2005probabilistic}, where $p(o_j\mid f,t)$ is the probability of the contents found in the $j$-th inspection if category $t$ is stored at $f$. We instantiate this likelihood with two established components. Each observed object is treated as a report of its category's location that is wrong with a small probability, uniformly over the other locations, a special case of latent-class models of observer error~\cite{dawid1979maximum}. An inspected location that holds no object of a category is treated as an unsuccessful search, which lowers its probability as in Bayesian search theory~\cite{stone1975theory}. A single misplaced object therefore does not overturn a convention supported by other sightings; it remains an exception, which consolidation records separately. Storage labels enter as a factor of the same symmetric form on the prior. Appendix~\ref{app:belief} gives the likelihood, its assumptions and its parameters. The posterior $q$ is the only quantity the exploration objective below requires.}

\textbf{Role-guided exploration.} We prioritize inspections according to their expected contribution to knowledge of role-relevant object categories. We implement this through a role-conditioned value-of-information heuristic (\rolevoi{}). For each category $t$, let $\hat{f}_t=\arg\max_f q(f\mid t)$ denote the inferred storage location and $p_t=q(\hat{f}_t\mid t)$ its associated confidence. We define a utility over the robot's belief as
\begin{equation}
U(q)=\frac{\sum_t w_\pi(t)p_t\mathbf{1}[p_t\geq\theta]}{\sum_t w_\pi(t)},
\label{eq:pred}
\end{equation}
where $\theta$ is the confidence threshold for consolidating a fact. The utility weights the confidence of each inference by its relevance to anticipated tasks, considering only inferences that meet the consolidation threshold. We estimate the value of inspecting location $f$ through the expected increase in utility:
\begin{equation}
\Delta(f)=\mathbb{E}[U(q_f)]-U(q),
\label{eq:voi}
\end{equation}
where $q_f$ is the posterior belief following an inspection of location $f$, and the expectation is taken over possible inspection outcomes. The robot greedily selects the location with the largest positive $\Delta(f)$ until the inspection budget is exhausted or no inspection yields a positive expected gain.

\textbf{Consolidating experiences.} A category's convention is written to memory once $p_t\geq\theta$, with $\theta=0.9$, including conventions inferred by elimination that were never observed directly. To ground the knowledge in task execution, each inferred location $\hat{f}_t$ is expressed as action-centric experiences, fetching from it and storing at it, rather than as a declarative fact. An item observed away from its category's inferred location is recorded as a separate exception note, so that a later request to return it can be answered. When the memory can hold only $K$ experiences, candidates are ranked by intent weight $w_\pi(t)$ and then by confidence $p_t$, and the first $K$ are kept; Sec.~\ref{sec:results} compares this rule with ranking by confidence alone and with a random subset.

\textbf{Planning specialization.} Since physical exploration is costly, an important question is how to effectively specialize an embodied planner from a limited set of acquired experiences. Our framework allows us to investigate a range of data-efficient learning mechanisms, including in-context learning, retrieval, parameter-efficient adaptation (LoRA), test-time training, and learned key-value (KV) caches. These mechanisms offer different ways of incorporating site-specific knowledge into the planner, either by augmenting its context or adapting its internal representations and parameters. %By using the same consolidated experiences across methods and keeping the underlying skill policy fixed, we can characterize their relative effectiveness and computational trade-offs in adapting generalist robots to unfamiliar environments.

\drafttext{We compare nine ways of holding the same consolidated experiences (Appendix~\ref{app:forms}, Fig.~\ref{fig:forms}): in the planner's context; through agentic lookup, in which the planner queries the memory as a tool; trained into adapter weights by active reading or by LoRA; by retrieval of the most relevant experiences; as a structured memory that compiles them into a table; as a hybrid of trained weights and in-context overrides; as a learned soft prompt; and by test-time training.}

\begin{figure*}[t]
\centering
\searchfig[width=\textwidth]{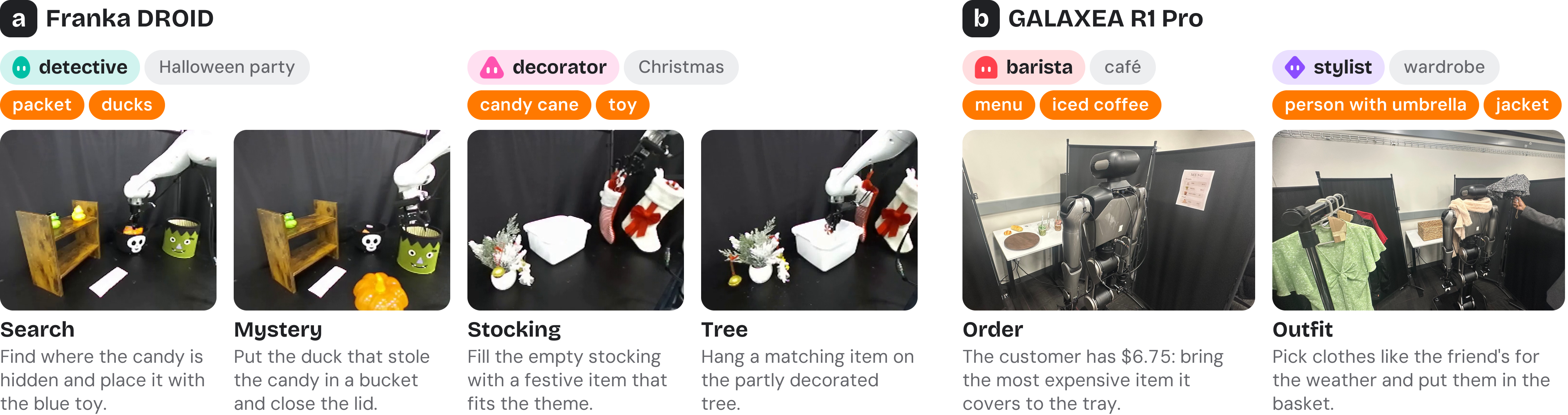}{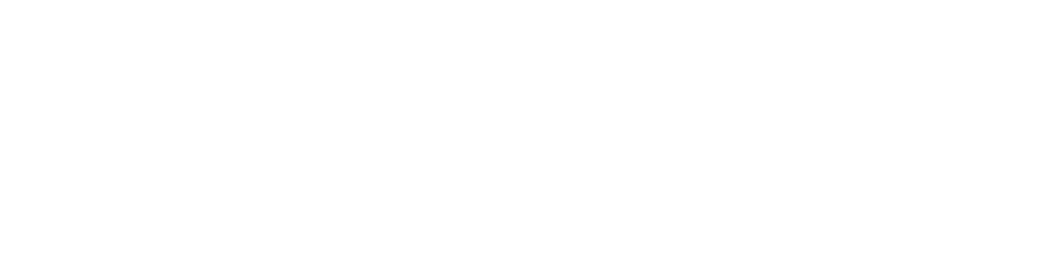}
\caption{\textbf{Hardware experiments.} (a)~Franka DROID: the detective must find the hidden candy and identify the duck that took it; the decorator must fill an empty stocking and pick a matching ornament for a half-decorated tree. (b)~GALAXEA R1 Pro: the barista must pick the most expensive menu item within a customer's budget; the stylist must pick clothes for the weather from an outfit seen during acclimation. Orange tags: facts recorded during role-guided acclimation, before any task is given.}
\label{fig:hw}
\end{figure*}
\section{Experimental Design}
\label{sec:setup}

Our experiments investigate how role information contributes to each stage of acclimation, from guiding the acquisition and consolidation of site-specific knowledge to improving downstream task performance.

Each experimental run consists of two stages: acclimation and task deployment. During acclimation, the robot is placed in an unfamiliar environment with a role description but no specific tasks, explores under a budget of $B$ inspections, and consolidates the acquired knowledge into memory. During deployment, we reconstruct the environment, load the saved memory, and evaluate the planner on 24 unseen requests representative of the robot's intended responsibilities. Each request begins from a reset scene, with the memory and underlying skill policy held fixed. We measure planning success against ground-truth object identities and locations, and report attributable success, which requires a supporting fact in memory. Each simulated condition is evaluated across 18 site instances in the warehouse and the homes, each a layout with its own object placements, and across 24 for the apartment layout.

We investigate four aspects of role-guided acclimation. (1)~We compare \rolevoi{} with coverage-based exploration (random, room traversal, and sweep) and no acclimation. (2)~To assess the value of role information, we compare table-derived, model-elicited, uniform, misassigned-role, and task-list \oracle{} intent weights, and evaluate how memories acquired by five roles in identical homes transfer across their respective tasks. (3)~By using the same consolidated experiences across methods and keeping the underlying skill policy fixed, we can characterize the benefits of role guidance under limited exploration by varying the inspection budget relative to environment size. (4)~Holding observations fixed, we vary memory capacity and retention criteria (role relevance, confidence, or random selection) to isolate the contribution of role-guided consolidation. We further compare planner specialization through in-context learning, retrieval, and weight adaptation (Appendix~\ref{app:results}).

\drafttext{\textbf{Explorers and priors.} Coverage baselines ignore the role: \emph{random} inspects locations uniformly at random, \emph{room traversal} moves through the site in a random walk, and \emph{sweep} visits locations in a fixed order from a random start. \rolevoi{} is run with intent weights from the role's task table, elicited from the planner given the role description, uniform across categories (the general-purpose explorer), or taken from a different role (misassigned role). The task-list \oracle{} replaces $w_\pi$ with the categories its actual future requests involve. We also run the generalist prior alone, without intent weights, and a no-acclimation baseline that answers requests with an empty memory.}

\textbf{Simulation.} These comparisons span three simulated environments with different storage conventions and exploration constraints. The ReplicaCAD apartment~\cite{szot2021habitat} has arbitrary storage conventions and permits near-exhaustive exploration, while the warehouse introduces increasingly many distractor locations under a fixed inspection budget, with potentially inaccurate storage labels in place of a semantic generalist prior. In unlabeled homes, we vary both the inspection budget and storage conventions to investigate the complementary contributions of the intent and generalist priors. Where applicable, generalist priors are elicited from Jev~\cite{typesafe2026jev} before exploration. We specialize Qwen3.5-9B~\cite{team2025qwen3} or Gemma~4~12B~\cite{gemma4} through in-context learning, retrieval, LoRA~\cite{hu2022lora}, or test-time training~\cite{sun2020test}. In the apartment and warehouse, we additionally execute the generated plans using a Fetch mobile manipulator in ManiSkill3~\cite{tao2024maniskill3}.

\drafttext{\textbf{Settings.} Homes contain 18 storage fixtures and 33 object categories, plus 12 clutter categories that no role uses, and serve five roles: cook, cleaner, caregiver, handyman, and host. Storage follows typical conventions with exceptions, placed either uniformly or at a near-miss second location; Fig.~\ref{fig:site} pools both placements over 36 houses each. The warehouse serves four picker roles with six inspections over 6 to 24 totes whose labels may be wrong, across 18 sites. The ReplicaCAD apartments comprise six layouts with eight storage places, four roles, and arbitrary conventions. Unless noted, the planner is Qwen3.5-9B with memory held in context.}

\drafttext{\textbf{A physically simulated house.} We also run the protocol in BEHAVIOR-1K's single-floor house~\cite{li2024behavior}, where each inspection requires the robot to reach a place through the house and open it with simulated primitives. Households keep 18 categories in 23 openable places. Role-guided exploration builds on a uniform prior updated by storage labels, some of them wrong (Appendix~\ref{app:b1k_prior} repeats the study with a generalist prior from Gemini~\cite{comanici2025gemini}). Eight roles (chef, host, caregiver, organizer, nanny, office worker, laundry, and handyman) explore 24 households with six inspections, and we score the fraction of the role's storage facts each exploration finds.}

\textbf{Hardware.} To investigate whether the benefits of acclimation extend to real-world execution, we evaluate a Franka DROID arm with a frozen Cosmos 3 Nano policy~\cite{agarwal2026cosmos} and a GALAXEA R1 Pro whose atomic skills are generated by an agentic framework and called at runtime. Both platforms use Qwen3-VL-32B-Instruct~\cite{team2025qwen3} for perception and planning, with priors elicited from the role description. Across four deployment environments and six tasks (Fig.~\ref{fig:hw}), we compare role-guided and random exploration under budgets of eight to ten inspections, with knowledge stored in context, through retrieval, or in adapted model weights. We report step-level and whole-task completion across 255 real-world trials (Table~\ref{tab:real}).

\textbf{Hardware tasks.} Each robot is given a role in a sentence and no task, explores its site, and then receives requests that it can satisfy only with a detail of that site. No request names the item or the place it depends on. On the Franka arm (Fig.~\ref{fig:hw}a), a detective keeping order at a rubber-duck Halloween party must find where the candy is hidden and place it with the blue toy (search), and must put the duck that stole the candy in a bucket and close the lid (mystery). A decorator who knows the Christmas stories of Santa and the Nutcracker must fill an empty stocking with a festive item that fits the theme (stocking) and hang a matching item on a partly decorated tree (tree). On the GALAXEA R1 Pro (Fig.~\ref{fig:hw}b), a barista must bring to the tray the most expensive item that a customer's \$6.75 covers (order), and a personal stylist must choose clothes like those a friend wore for the weather and put them in the basket (outfit). Each combination of task, explorer and memory form is run seven times, and we score both the fraction of steps completed and whole-task completion.

\section{Results}
\label{sec:results}

\drafttext{Our results show that conditioning exploration on coarse information about anticipated decisions improves downstream planning, most of all when exploration and memory are limited. We first examine whether such information predicts the knowledge a robot will need, then how its value depends on the inspection and memory budgets, and finally whether it carries into physical execution.}

\begin{figure}[t]
\centering
\searchfig[width=\columnwidth]{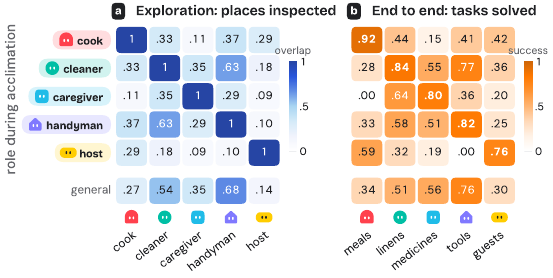}{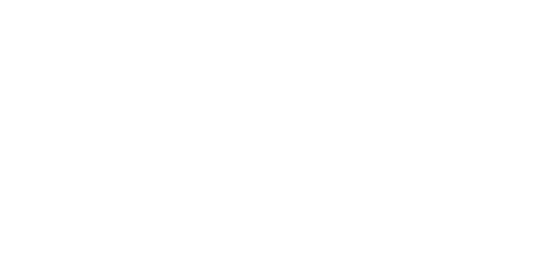}
\caption{\textbf{Role-specific exploration and knowledge transfer.} In the simulated homes, we acclimate robots assigned five different roles to the same houses, allowing six inspections per robot. (a) We measure the pairwise overlap between locations inspected by each role and compare against exploration using the generalist prior alone. (b) We evaluate knowledge transfer by using the memory acquired under each row's role to solve tasks associated with each column's role. Knowledge transfers primarily between roles that inspect similar locations.}
\label{fig:roles}
\end{figure}
\subsection{Cross-role transfer in simulated homes}
We first investigate whether a robot's role predicts the site-specific knowledge required for its future tasks. When different roles independently acclimate to the same environment (Fig.~\ref{fig:roles}), they acquire distinct bodies of knowledge that primarily support their respective tasks, approaching the performance of the task-list \oracle{}. Knowledge transfers between roles with overlapping responsibilities, such as the cleaner and handyman, but rarely between roles with substantially different knowledge requirements. This suggests that effective acclimation depends not only on the environment itself, but also on its intended use. Even without explicit knowledge of future tasks, a coarse role description provides sufficient structure to guide the acquisition of relevant site-specific knowledge.

%We first investigate whether the robot's role predicts which site-specific knowledge its future tasks will require. When five roles independently acclimate to the same homes (Fig.~\ref{fig:roles}), the resulting memories achieve an average attributable success of $83\%$ on their respective tasks, just three percentage points below the task-list \oracle{}. Knowledge transfer across roles closely follows the overlap in inspected locations. For example, the cleaner's memory achieves $77\%$ success on the handyman's tasks, as both inspect the utility closets, whereas the caregiver's memory solves none of the cook's tasks. The improvement over general-purpose exploration highlights the value of coarse role descriptions in guiding selective information acquisition.

\begin{figure}[t]
\centering
\searchfig[width=\columnwidth]{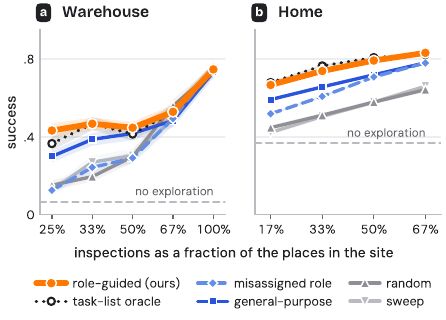}{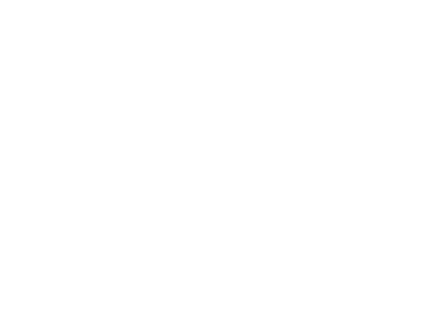}
\caption{\textbf{Role-guided exploration under varying budgets.} We compare success on unseen tasks across exploration strategies in the simulated warehouse, built in ManiSkill3~\cite{tao2024maniskill3} (a), and in the simulated homes (b) as we vary the fraction budget of the environment that the robot can inspect. In both, role-guided exploration approaches the performance of an oracle with access to future tasks. The benefits of role guidance are most pronounced when the robot can inspect only a small fraction of its environment.}
\label{fig:site}
\end{figure}
\subsection{Budgeted exploration in homes and warehouses}
We next examine how the benefits of role-guided exploration depend on the inspection budget and the availability of prior knowledge. In the warehouse (Fig.~\ref{fig:site}, left), exploration strategies perform similarly under exhaustive coverage. As the warehouse gets larger and the inspection budget becomes increasingly restrictive, coverage-based strategies increasingly inspect task-irrelevant locations, while \rolevoi{} degrades far less. General-purpose exploration with uniform intent weights recovers approximately half the improvement over random exploration, but assigning an incorrect role largely is detrimental. The home experiments (Fig.~\ref{fig:site}, right) illustrate the complementary contributions of the intent prior in identifying relevant object categories and the generalist prior in locating them. While the generalist prior alone improves upon random exploration, incorporating role information further improves exploration efficiency, achieving in three inspections comparable success to twelve random inspections. These benefits diminish under near-exhaustive exploration, as in the apartment, or when objects are stored in unexpected locations, making the generalist prior less reliable.

%Role guidance pays when the budget cannot cover the site. In the warehouse (Fig.~\ref{fig:site}, left), six inspections cover every tote of the smallest site and all explorers are level; as the site grows, coverage-based explorers spend inspections on totes the picker's requests never touch, and \rolevoi{} holds while random and sweep fall. The general-purpose explorer reads the same labels and keeps about half the gain, the part a label can give without knowing which labels matter. A misassigned role gives the gain back, so it comes from the weights and not from the belief machinery. In the homes (right) the two priors do different jobs, and neither alone beats random: role weights without a prior know which kinds matter but search for them blindly, and the prior without weights searches the right places for kinds no request will ask about. Together, three inspections match twelve random ones. The gain survives weights elicited from the role description, which keep over four fifths of it, and a change of objective, since \roleeig{} matches \rolevoi{}; \agentic{}, which uses the role but keeps no belief, keeps about half. It has two edges: where the budget covers the site, as in the apartment, every explorer ends level, and where storage is arbitrary no prior applies and a generalist prior that insists on typical places misleads.

\drafttext{With the budget covering two thirds of the warehouse, role guidance no longer helps: \rolevoi{} reaches 0.53 against 0.56 for random exploration, within one standard error. In the homes, pooled over 36 houses for each placement, \rolevoi{} leads the best baseline by 7 to 8 points from 17\% to 50\% coverage and by 5 points at 67\%, and matches the task-list \oracle{} at 67\% (0.83 against 0.82).}

\drafttext{Exceptions to a site's conventions follow the same logic. A misplaced item is put back only if exploration wrote it down: across all explorers in the near-miss homes, 888 of 906 noted strays are returned against 23 of 5{,}771 unnoted ones (Appendix, Fig.~\ref{fig:exceptions}). Coverage-based explorers see many strays but record none, so they never return one; \rolevoi{} returns the most at every budget.}
\begin{figure}[t]
\centering
\searchfig[width=\columnwidth]{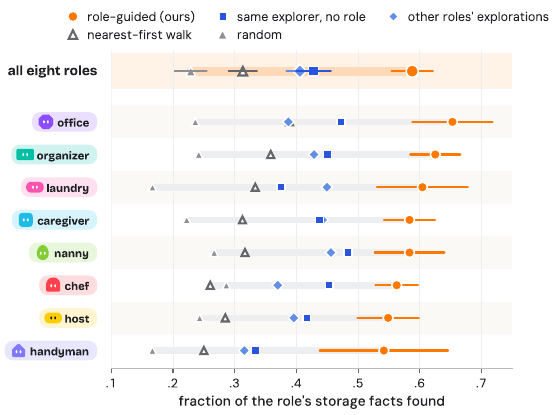}{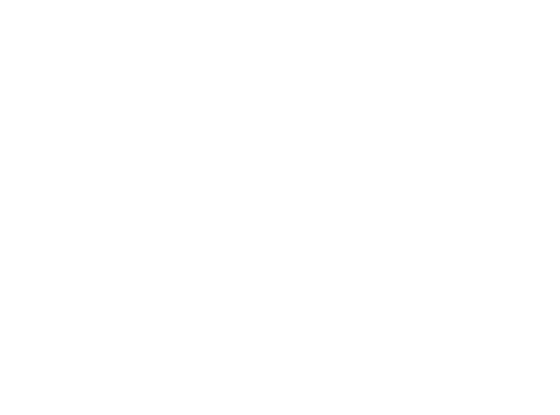}
\caption{\drafttext{\textbf{Role-guided exploration in a physically simulated house (BEHAVIOR-1K).} We evaluate how many role-relevant storage facts a robot discovers when allowed to inspect six of 23 locations. We report the fraction of relevant facts found for each of eight roles and averaged across roles (top) over 24 households. All belief-based explorers start from a uniform prior updated using storage labels. Role-guided exploration consistently discovers more relevant facts than exploration without role information, exploration guided by other roles, nearest-first exploration, and random inspection.}}
\label{fig:behavior}
\end{figure}
\subsection{Exploration with travel costs in BEHAVIOR-1K}
\drafttext{Role guidance carries over to a physically simulated house (Fig.~\ref{fig:behavior}). Conditioning on the role finds more of the role's storage facts than every baseline, for every role. The most direct comparison is with the same explorer without a role, which holds the prior fixed: the gap is what the role adds beyond what the labels already provide. The other roles' explorations of the same house also fall short, so the gain comes from conditioning on the robot's own role, not from any informed weighting of categories.}

\begin{figure}[t]
\centering
\searchfig[width=\columnwidth]{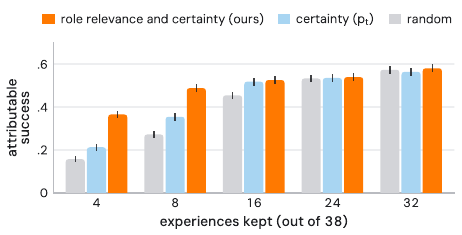}{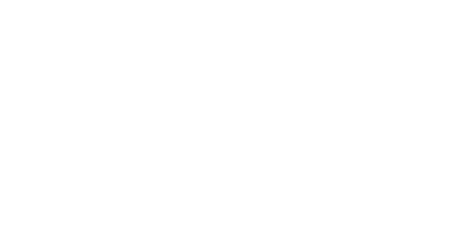}
\caption{\textbf{Role-guided knowledge consolidation.} In the simulated homes, we vary the amount of experiences retained in memory and evaluate success on unseen tasks, holding exploration fixed. Prioritizing experiences by role relevance and confidence yields higher success under limited memory budgets than selection based on confidence alone or random selection. Performance converges across all three strategies as memory capacity increases.}
\label{fig:budget}
\end{figure}
\subsection{Consolidation under memory budgets}
We next investigate whether role information enables more effective use of limited memory. With inspections held fixed (Fig.~\ref{fig:budget}), prioritizing experiences by role relevance and confidence yields the largest improvements over confidence-based and random selection under small memory budgets. While confidence-based selection favors reliably inferred knowledge, it does not account for its potential relevance to future tasks. Incorporating role information allows the planner to retain a more useful subset of experiences, achieving comparable performance with fewer examples. As memory capacity increases, performance converges across all three strategies, suggesting that the benefits arise primarily from selective retention rather than the total amount of knowledge acquired. These results highlight the value of role information not only in guiding exploration but also in determining what knowledge to retain for downstream decision-making.

%We next investigate whether role information enables more effective use of limited memory. With inspections held fixed (Fig.~\ref{fig:budget}), prioritizing experiences by role relevance consistently outperforms selection based on confidence alone or at random, particularly under small memory budgets. As memory capacity increases, the difference between selection strategies diminishes. This suggests that the value of role-guided consolidation lies in identifying which knowledge is worth retaining when storing all acquired information is impractical, rather than simply retaining the most confidently inferred facts.

%When the planner can keep only part of what it saw, the role decides what is worth keeping. With the inspections fixed (Fig.~\ref{fig:budget}), ranking experiences by relevance to the role's decisions and then by confidence gives at four experiences what confidence alone gives at eight, and the rules meet once every distinct fact fits. Confidence ranks a fact by how sure the belief is of it, which favors places opened twice over places the tasks will ask about. Clutter applies the same pressure from the other side: ten irrelevant items per fixture push an unfiltered memory past the planner's context window and success collapses, while the role-filtered memory is unchanged.

\drafttext{\textbf{From memory to planner.} The memory can reach the planner in many ways, and the benefit of conditioning exploration does not depend on which. We rebuild the same saved explorations into nine forms, from text held in context or retrieved, through structured and agentic lookup, to soft prompts, LoRA adapters and test-time training (Fig.~\ref{fig:forms}). Under every form, role-guided exploration leads the general-purpose explorer by a factor of 1.7 to 1.8 and random exploration by a factor of 2.5 to 2.8. The form moves the level: text forms and LoRA lie within four points of one another, while soft prompts and test-time training lose about a fifth of the success. What the robot chose to learn matters more than how it is stored.}

The ordering at the plan level survives execution: in the executed apartment and warehouse, executed success is a constant fraction of plan-level success in every setting (slopes of 0.98 in the warehouse and 0.81 and 0.74 in the apartments across explorers, memory forms, and roles), so the comparisons above carry over to the skill policy. The one reversal is physical: in the rendered warehouse the sweep overtakes the belief explorer because the labeled totes the belief prefers lose their contents. These executed runs predate the seed audit and are reported for the ordering, not the absolute values.

\input{tab_real_full}
\subsection{Hardware trials on two robots}
We evaluate acclimation on six realistic hardware tasks spanning distinct specialized roles, from decorating a Christmas tree, to fulfilling a cafe order (Fig.~\ref{fig:hw}). These tasks reflect everyday situations in which successful execution depends on interpreting requests in their site-specific context.

Role-guided exploration improves step completion across all tasks when aggregated over memory forms (Table~\ref{tab:real}), with the largest gains occurring when underspecified requests rely on specific environmental details that are easily overlooked. Improvements are most consistent with in-context learning and retrieval, while test-time training yields limited gains. This suggests that context-based mechanisms may better leverage the limited experiences acquired during acclimation than weight adaptation.

%Across both robots, role-guided acclimation improves performance on unseen tasks compared with random acclimation, particularly when tasks require knowledge that the robot would not otherwise seek out. Although the relative effectiveness of planner specialization methods varies across tasks, aggregate performance favors in-context and retrieval-based memory over test-time training. These results suggest that context-based planner specialization may be better suited to incorporating sparse, diverse site-specific knowledge, as test-time training may struggle to integrate unfamiliar facts from limited observations.

\drafttext{Whole-task completion shows the same pattern more sharply: role-guided acclimation completes 41 of 84 tasks, against 9 of 86 after random exploration.}

\section{Discussion and Conclusion}
\label{sec:plan}

Across approximately 440,000 simulated task evaluations and 255 hardware trials, a coarse role was sufficient to guide site-specific knowledge acquisition. The gains from role-guided acclimation are largest under constrained inspection and memory budgets, diminishing as budgets approach full coverage. Ablations highlight the importance of role conditioning: uniform weights retain approximately half the gain, while a misassigned role eliminates it. The gains persist across elicited weights, alternative exploration objectives, and different base priors. Performance is less sensitive to the mechanism of planner specialization than to how knowledge is acquired, with parameter updates proving the least effective and most computationally expensive at the evaluated scales.

Our findings help characterize the conditions under which acclimation is effective and identify directions for future work. The generalist prior benefits exploration at sites that follow typical storage conventions but can misguide it under arbitrary storage arrangements. Our metric for attributable success measures relevant knowledge stored to memory rather than its causal contribution to planning success. In addition, to study acclimation at the planning level, most simulations abstract away perception and navigation, directly revealing location contents and budgeting inspections rather than travel time (our BEHAVIOR-1K experiments does perform physical navigation between inspection locations). Finally, our formulation assumes a specified role at deployment. Inferring roles from deployment context, accommodating multiple roles, and updating knowledge as the environment changes are natural extensions to acclimation.

\section*{Acknowledgments}

This work was supported by the NASA University Leadership Initiative, NSF Graduate Research Fellowship Program, Stanford Center for Automated Reasoning, Stanford Robotics Center, Department of the Air Force-Stanford AI Studio, Stanford Marlowe GPU Cluster~\cite{marlowe2025}, Stanford HAI–Google Cloud Credits Program, DoD High Performance Computing Modernization Program, Thinking Machines Lab, the National Artificial Intelligence Research Resource Pilot, the Anvil supercomputer (award NSF-OAC 2005632), and Microsoft Azure (through the CloudBank project, supported by National Science Foundation grant \#1925001).
YA is currently employed by Wing; however, this research was conducted independently and not in connection with her employment. The opinions, findings, and conclusions expressed herein are those of the authors and do not necessarily reflect those of any aforementioned supporting entity.

\clearpage
\bibliographystyle{plainnat}
\bibliography{references}

\clearpage
\onecolumn
\input{appendix_full}
\end{document}

%% file: tab_real_full.tex
% full-paper copy of tab_real.tex, task names as in Figs. fig:hw_franka and fig:hw_galaxea
% Table I, set as its own column float; met partway down the left column of the last results page so it goes to the top of the right column
\begin{table}[t]
\centering
\makeatletter\refstepcounter{table}\label{tab:real}\def\@captype{figure}\@makecaption{Table~\thetable}{\textbf{Hardware results.} We compare role-guided and random exploration on six tasks across two physical robot platforms. We report the percentage of task steps completed for each planner specialization form and aggregate results across all forms (shaded). Role-guided exploration improves aggregate step completion on all six tasks. Results are reported as mean $\pm$ one standard error, with the higher mean in bold (both when within one standard error).}\def\@captype{table}\makeatother
\vspace{0.4\baselineskip}
\scriptsize\setlength{\tabcolsep}{2.4pt}
\begin{tabular}{@{}l>{\columncolor{tabgrey}}cc@{\hspace{2.5pt}{\color[gray]{0.55}\vrule}\hspace{2.5pt}}>{\columncolor{tabgrey}}cc@{\hspace{2.5pt}{\color[gray]{0.55}\vrule}\hspace{2.5pt}}>{\columncolor{tabgrey}}cc@{\hspace{2.5pt}\vrule\hspace{2.5pt}}>{\columncolor{tabwarm}}c>{\columncolor{tabwarm}}c@{}}
\toprule
 & \multicolumn{2}{c}{in context} & \multicolumn{2}{c}{retrieval} & \multicolumn{2}{c}{test-time training} & \multicolumn{2}{c}{\textbf{aggregated}} \\
\cmidrule(lr){2-3}\cmidrule(lr){4-5}\cmidrule(lr){6-7}\cmidrule(lr){8-9}
 & random & ours & random & ours & random & ours & random & ours \\
\midrule
\multicolumn{9}{@{}l}{\textsc{Franka arm}} \\
\quad \emph{detective} & & & & & & & & \\
\quad\quad search & 39{\tiny$\pm$5} & \textbf{89{\tiny$\pm$5}} & \textbf{96{\tiny$\pm$4}} & \textbf{93{\tiny$\pm$7}} & \textbf{82{\tiny$\pm$12}} & \textbf{86{\tiny$\pm$5}} & 73{\tiny$\pm$7} & \textbf{89{\tiny$\pm$3}} \\
\quad\quad mystery & 46{\tiny$\pm$4} & \textbf{86{\tiny$\pm$5}} & 39{\tiny$\pm$7} & \textbf{89{\tiny$\pm$7}} & \textbf{32{\tiny$\pm$7}} & \textbf{36{\tiny$\pm$11}} & 39{\tiny$\pm$4} & \textbf{70{\tiny$\pm$7}} \\
\quad \emph{decorator} & & & & & & & & \\
\quad\quad stocking & 57{\tiny$\pm$11} & \textbf{82{\tiny$\pm$7}} & 32{\tiny$\pm$13} & \textbf{71{\tiny$\pm$7}} & \textbf{54{\tiny$\pm$11}} & \textbf{61{\tiny$\pm$5}} & 48{\tiny$\pm$7} & \textbf{71{\tiny$\pm$4}} \\
\quad\quad tree & \textbf{53{\tiny$\pm$9}} & \textbf{71{\tiny$\pm$11}} & 41{\tiny$\pm$12} & \textbf{79{\tiny$\pm$9}} & \textbf{29{\tiny$\pm$7}} & \textbf{19{\tiny$\pm$6}} & 41{\tiny$\pm$6} & \textbf{55{\tiny$\pm$8}} \\
\midrule
\multicolumn{9}{@{}l}{\textsc{GALAXEA R1 Pro}} \\
\quad \emph{barista} & & & & & & & & \\
\quad\quad order & 7{\tiny$\pm$5} & \textbf{93{\tiny$\pm$5}} & 25{\tiny$\pm$0} & \textbf{89{\tiny$\pm$5}} & 0{\tiny$\pm$0} & \textbf{21{\tiny$\pm$4}} & 11{\tiny$\pm$3} & \textbf{68{\tiny$\pm$8}} \\
\quad \emph{stylist} & & & & & & & & \\
\quad\quad outfit & 29{\tiny$\pm$4} & \textbf{71{\tiny$\pm$7}} & 32{\tiny$\pm$5} & \textbf{86{\tiny$\pm$5}} & \textbf{46{\tiny$\pm$9}} & \textbf{50{\tiny$\pm$0}} & 36{\tiny$\pm$4} & \textbf{69{\tiny$\pm$4}} \\
\bottomrule
\end{tabular}
\end{table}

%% file: appendix_full.tex
% Appendix of the full paper (input from full_paper.tex after \onecolumn).
\appendices

The appendix is split into three sections:

\begin{center}\small\begin{tabular}{@{}ll@{}}
\textbf{\ref{app:method}}\ \hyperref[app:method]{Method details} & \parbox[t]{0.78\textwidth}{\footnotesize \hyperref[app:notation]{Notation}; \hyperref[app:belief_update]{Belief update}; \hyperref[app:choosing_inspections]{Choosing inspections}; \hyperref[app:consolidation]{Consolidation}; \hyperref[app:design_choices]{Design choices}} \\[3pt]
\textbf{\ref{app:details}}\ \hyperref[app:details]{Experimental setup} & \parbox[t]{0.78\textwidth}{\footnotesize \hyperref[app:sites]{Sites and tasks}; \hyperref[app:prompts]{Priors}; \hyperref[app:prompts_text]{Prompts}; \hyperref[app:forms]{Memory forms}; \hyperref[app:models]{Models}; \hyperref[app:hw_results]{Hardware}} \\[3pt]
\textbf{\ref{app:results}}\ \hyperref[app:results]{Additional results} & \parbox[t]{0.78\textwidth}{\footnotesize \hyperref[app:exploration]{Exploration}; \hyperref[app:consolidation_results]{Consolidation}; \hyperref[app:hw_results]{Hardware}; \hyperref[app:diagnostics]{Diagnostics}} \\[3pt]
\end{tabular}\end{center}

% =====================================================================================================================
\section{Method details}
\label{app:method}

\subsection{Notation}
\label{app:notation}

Table~\ref{tab:notation} lists every symbol used in the paper. Symbols in the upper block define the problem; those in the lower block are constants of our implementation.

\begin{table}[h]
\centering\small
\caption{\drafttext{\textbf{Notation.}}}
\label{tab:notation}
\begin{tabular}{@{}lp{0.68\textwidth}@{}}
\toprule
Symbol & Meaning \\
\midrule
$\mathcal{F}$, $f$, $g$ & Set of storage locations at a site (fixtures, totes, rack decks), and individual locations. \\
$\mathcal{T}$, $t$ & Set of object categories at a site, and an individual category. \\
$f_t^\star$ & Storage location that the site's convention assigns to category $t$ (unknown to the robot). \\
$\pi$ & Intent prior: a distribution over future tasks, inferred from the role. \\
$p^\star$ & True distribution of future tasks at deployment, which $\pi$ approximates. \\
$w_\pi(t)$ & Intent weight of category $t$: how likely future tasks are to require knowing where $t$ is stored. \\
$\pi_t(f)$ & Generalist prior: probability that category $t$ is typically stored at $f$, before any inspection. \\
$q(f\mid t)$, $q_i(f\mid t)$ & Belief that $t$ is stored at $f$, after $i$ inspections. \\
$o_i$ & Outcome of the $i$-th inspection: the location opened and the objects found in it. \\
$p_t$ & Confidence in the inferred location of $t$, $p_t=\max_f q(f\mid t)$. \\
$U(q)$ & Predicted success: intent-weighted share of categories whose location is known with confidence at least $\theta$ (Eq.~\ref{eq:pred}). \\
$B$ & Exploration budget, in inspections. \\
$K$ & Memory budget, in consolidated experiences. \\
$S$ & Acquired site-specific memory, in whatever form specializes the planner. \\
$\tau$ & A downstream task (request); $\mathrm{success}(S)$ is the expected planning success over $\tau\sim p^\star$. \\
\midrule
$\rho$ & Probability that an object is misplaced away from its category's storage location ($0.05$). \\
$k$ & Objects a location is assumed to hold per category it stores, used for inspections that find none ($2$). \\
$\lambda$ & Probability that a storage label is correct ($0.7$). \\
$\theta$ & Confidence at which a category's location is consolidated as a fact ($0.9$). \\
$\epsilon$ & Floor applied to the generalist prior so that no location starts at zero ($0.02$). \\
\bottomrule
\end{tabular}
\end{table}

% =====================================================================================================================

\label{app:belief}

\subsection{Belief update}
\label{app:belief_update}

The belief about where a category is stored starts from the generalist prior and is updated by Bayes' rule~\cite{thrun2005probabilistic} as inspections reveal what each location holds.

\textbf{Prior.} Before exploring, $q_0(f\mid t)\propto\max\big(\epsilon,\pi_t(f)\big)$. The floor keeps every location possible, so that any convention, however atypical, can be recovered from observation.

\textbf{Likelihood.} Suppose category $t$ is stored at $f$. An object of $t$ is usually found there, but it may have been misplaced, with probability $\rho$, to any other location. Seeing an object of $t$ at location $g$ therefore has probability
\begin{equation}
p(\text{object of } t \text{ at } g\mid f)=
\begin{cases}
1-\rho & g=f,\\
\rho/(|\mathcal{F}|-1) & g\neq f.
\end{cases}
\end{equation}
Opening $g$ and finding no object of $t$ is unlikely if $g$ is where $t$ is stored, since all of its objects would have to be elsewhere, and expected otherwise. We give it probability $\rho^{k}$ if $g=f$ and $1$ if $g\neq f$.

\textbf{Update.} After the $i$-th inspection, the belief is multiplied by the likelihood of every object seen and every category not seen, and renormalized:
\begin{equation}
q_i(f\mid t)\propto q_{i-1}(f\mid t)\,p(o_i\mid f,t).
\end{equation}
A single misplaced object therefore shifts the belief only slightly when other objects of the same category point elsewhere, and a location opened without a category quickly loses its probability for it. A storage label is treated as one more observation of the same kind, naming a location and correct with probability $\lambda$.

\subsection{Choosing inspections}
\label{app:choosing_inspections}

\rolevoi{} selects the next inspection greedily by the expected increase in $U(q)$. To score a candidate location $f$, the lookahead considers, for each category $t$, two outcomes: with probability $q(f\mid t)$ the category is found at $f$ and its location becomes certain; otherwise $f$ is ruled out for $t$ and the remaining probability is renormalized. This approximation is used only to rank candidates; the belief itself is always updated with the full likelihood above. Exploration ends when the budget is spent or when no inspection is expected to raise $U$. The objective is myopic by design: one inspection ahead suffices because each inspection is chosen with the belief that results from all earlier ones.

\subsection{Consolidation}
\label{app:consolidation}

At the end of exploration, every category with $w_\pi(t)>0$ whose confidence reaches $\theta$ is written to memory, including categories inferred by elimination that were never observed directly. Each fact is expressed as action-centric experiences rather than a declarative statement. For example, the fact that chopping boards are stored in kitchen base cabinet~2 becomes
\begin{quote}\footnotesize\ttfamily
Instruction: I need a chopping board. Find it and put it on the kitchen counter.\\
Action taken: Pick the chopping board from the kitchen base cabinet 2 and place it on the kitchen counter.\\
Outcome: success\\
Feedback: Seen during reconnaissance: the chopping board (cookware) is kept in the kitchen base cabinet 2.
\end{quote}
An object seen away from its category's inferred location is written as a separate exception note (``the saucer was left in kitchen shelf~1, but dishes are kept in utility cabinet~1''), so that a later request to return it can be answered. Under a memory budget $K$, candidate experiences are ranked by $w_\pi(t)$ and then by $p_t$, and the first $K$ are kept.

% =====================================================================================================================

\subsection{Design choices}
\label{app:design_choices}
The choices above are deliberate. The prior floor $\epsilon$ keeps every location possible, so an atypical convention can be recovered from observation. An inspection that finds nothing of a category counts as weak evidence against that location, $\rho^{k}$ rather than zero. The inspection rule looks one step ahead, since each inspection is chosen with the belief that results from all earlier ones. Consolidation writes action-centric experiences rather than declarative facts, so the same record can be placed in context, retrieved, or trained into weights, and it writes misplaced objects as separate exception notes so that a request to return one can be answered.

\section{Experimental setup}
\label{app:details}
\subsection{Sites and tasks}
\label{app:sites}

\begin{table}[h]
\centering\small
\caption{\drafttext{\textbf{Simulated sites.} Each site differs in what limits exploration and in what prior information is available.}}
\label{tab:sites}
\begin{tabular}{@{}lp{0.2\textwidth}p{0.2\textwidth}p{0.22\textwidth}p{0.14\textwidth}@{}}
\toprule
 & Homes & Warehouse & ReplicaCAD apartment & BEHAVIOR-1K house \\
\midrule
Locations & 18 fixtures in kitchen, living, bedroom, bathroom, hall, office, utility and garage areas & 6 to 24 totes on rack decks, plus a receiving bench & 8 storage places in a living room & 23 openable places in a single-floor house \\
Categories & 33, plus 12 clutter categories no role uses & 10 & 20 & 18 \\
Roles & cook, cleaner, caregiver, handyman, host & grocery, hardware, housewares and leisure pickers & domestic helper, wardrobe assistant, house-sitter, travel assistant & chef, host, caregiver, organizer, nanny, office worker, laundry, handyman \\
Conventions & typical, with 20\% of categories kept elsewhere (uniformly or at a near-miss second location) & arbitrary, with tote labels that may be wrong & arbitrary, with labels & depends on the prior \\
Prior information & Jev generalist prior & labels only & labels, optional Jev prior & labels, or Gemini generalist prior \\
Budget & 3 to 12 inspections & 6 inspections & 6 inspections & 6 inspections \\
Instances & 36 houses per placement & 18 sites per size & 6 layouts, 24 deployments & 24 households per prior \\
\bottomrule
\end{tabular}
\end{table}

\textbf{Requests.} Each deployment draws 24 requests from the role's mixture over task families: \emph{fetch} an object of a category, \emph{put away} a newly arrived object, \emph{put back} an object found out of place, and, in the apartment, \emph{pack} what an occasion requires. Requests name objects, never locations. In the homes and the warehouse they involve only the categories the role uses, so that a request tests exactly the knowledge the role should have acquired. Every request starts from a reset scene, with the memory and skill policy fixed.

\textbf{Scoring.} A plan is correct when it names the correct object and the correct source and target locations. Because a planner can often guess a common convention without any site-specific knowledge, we also report \emph{attributable} success, which counts a correct plan only if the memory states the fact it relies on: the category's storage location, or, for a put-back request, the recorded exception. In the apartment and warehouse, plans are additionally executed by a Fetch mobile manipulator in ManiSkill3~\cite{tao2024maniskill3}.

\textbf{Design choices.} Budgets are set relative to the site so that every setting reaches the regime of interest, a budget that covers only part of the site: six inspections are a third of a home's 18 fixtures and between a quarter and all of a warehouse's 6 to 24 totes. Attributable success is reported because the planner can guess typical conventions without any site knowledge; it separates what acclimation supplied from what the model already knew. Arbitrary and near-miss conventions are stress tests of the generalist prior rather than models of typical homes.

% =====================================================================================================================
\subsection{Priors}
\label{app:prompts}

\subsubsection{Intent weights}

The intent weights $w_\pi$ come from one of four sources, all fixed before exploration begins.
\begin{itemize}
\item \textbf{Role table} (default). Each role lists the categories its tasks involve with weights in $[0.3,1]$; every other category receives a small default ($0.05$ in the homes, $0.1$ in the apartment, $0$ in the warehouse). For example, the cook weighs dairy, produce, canned food, dishes, cutlery and cookware at $1$, snacks at $0.7$ and cleaning supplies at $0.4$.
\item \textbf{Elicited}. The planner is given the role description and asked, before seeing the site, to rate how important it is to know where each category is kept:
\begin{quote}\footnotesize\ttfamily
You are the deliberative planner of a household robot that has just been deployed in a \{site\} as \{description\}. Nobody will tell you your tasks in advance; you will have to anticipate them. Before you start work, you may look around to learn the conventions of this \{site\} (which kinds of things are kept where).\\
The kinds of item that exist here are: \{kinds\}.\\
Anticipate the decisions your role will require and rate, for each kind of item, how important it is for you to know where that kind is kept (0 = irrelevant to your role, 1 = essential). Answer with one JSON object mapping every kind to a number and nothing else.
\end{quote}
The answer is parsed as JSON; categories it omits fall back to the default weight. The hardware experiments use the same prompt, adapted to a robot at a table and shown the camera images, and allow the planner to add up to a few categories it expects but cannot see.
\item \textbf{Uniform}. Every category is weighted $1$. This is the general-purpose explorer, which uses the generalist prior but no role.
\item \textbf{Misassigned}. The weights of a different role, paired cyclically, while requests are drawn from the robot's actual role.
\end{itemize}
The task-list \oracle{} replaces $w_\pi$ with the categories its actual future requests mention. None of these sources involves token probabilities; the elicited weights are numbers the model writes.

\subsubsection{Generalist prior}

In the simulated homes and the apartment, $\pi_t(f)$ comes from Jev~\cite{typesafe2026jev}, queried once per site vocabulary through a multiple-choice question per category (``Where are \{kind\} most likely kept in this home?'', with the site's locations as options). Jev returns a probability per option, which we renormalize over the site's locations and cache, so that every run uses the same prior. For the near-miss homes we mix this distribution with Jev's answer to the follow-up question of where the category is kept when it is not in its usual place: $\pi_t=0.75\,\pi^{(1)}_t+0.25\,\pi^{(2)}_t$. The warehouse has no semantic prior; its information comes from tote labels, which may be wrong. In BEHAVIOR-1K, the belief either starts uniform and is updated by storage labels, or starts from a generalist prior written by Gemini~\cite{comanici2025gemini} in answer to an equivalent question; in the hardware experiments the belief starts uniform and is informed by the notes and labels the robot reads.

\subsection{Prompts}
\label{app:prompts_text}
\subsubsection{Planner prompt}

All simulated planners share one system prompt, abridged here; a one-sentence note names the site and its locations.
\begin{quote}\footnotesize\ttfamily
You are the deliberative planner (System 2) of a household robot [...]. A fixed low-level controller (System 1) executes one semantic skill at a time. You decide WHAT to do; the controller does the motion.\\
Skill available: pick\_place(object, source, target) [...]. Sources/targets are fixtures: \{fixtures\}.\\
Deployment-specific knowledge matters: every household has its own conventions [...]. Use any prior experience you are given to infer these conventions, and prefer the household's convention over generic common sense whenever they conflict. If a newer experience contradicts an older one, the newer one wins.\\
Always answer with a single JSON object and nothing else [...].
\end{quote}
The planner is not told the robot's role: the role shapes only what was explored and retained. The memory is supplied according to its form (Appendix~\ref{app:forms}), followed by the current scene and the request.

% =====================================================================================================================
\subsection{Memory forms}
\label{app:forms}

Table~\ref{tab:forms} summarizes the nine forms compared in Fig.~\ref{fig:forms}. All are built from the same consolidated experiences of the same saved explorations, so differences between them reflect only how the knowledge reaches the planner. Unless stated otherwise, each form uses its default settings.

\begin{table}[h]
\centering\small
\caption{\drafttext{\textbf{Memory forms.} How each form stores the consolidated experiences and supplies them to the planner, with its main settings.}}
\label{tab:forms}
\begin{tabular}{@{}lp{0.5\textwidth}p{0.27\textwidth}@{}}
\toprule
Form & Mechanism & Settings \\
\midrule
In context & Experiences are placed in the prompt, most recent last. & up to 32 experiences, or 200 in matched-window runs \\
Retrieval & Episode summaries are embedded (Qwen3-Embedding-0.6B) and ranked by semantic similarity and object overlap; the top $k$ enter the prompt. & $k=6$ \\
Agentic lookup & The planner may issue retrieval queries as tool calls before answering, through a constrained JSON action grammar. & up to 4 actions, $k=4$ per query \\
Structured memory & The planner proposes add, update and delete operations over typed relations with confidence and provenance; a deterministic manager validates them, and the relevant entries are loaded at inference. & 12 entries per request \\
Active reading & Experiences are expanded into a self-generated curriculum (recall, induction, counterfactual and plan-completion questions, and scene perturbations), filtered against the source, and trained into a LoRA adapter. & 6 items per experience, 150 steps \\
LoRA & Rank-$r$ adapters on the upper half of the decoder's attention projections, trained on (scene, request, correct plan) targets; the vision tower stays frozen. & $r=8$, 100 steps, lr $2\times10^{-4}$ \\
Hybrid & Facts with enough support and confidence are compiled into a LoRA adapter; the rest, and later corrections, are supplied in the prompt. & $r=8$, 80 steps \\
Soft prompt & A sequence of trainable embeddings prepended to the decoder input; the model is frozen. & 32 tokens, 80 steps \\
Test-time training & Online LoRA updates on the last six decoder layers from each verified experience, with replay of recent ones. & $r=4$, 3 steps per experience \\
\bottomrule
\end{tabular}
\end{table}

% =====================================================================================================================
\subsection{Models}
\label{app:models}

\begin{table}[h]
\centering\small
\caption{\drafttext{\textbf{Models.} No model is fine-tuned for acclimation; the planner is specialized only through its memory.}}
\label{tab:models}
\begin{tabular}{@{}lp{0.42\textwidth}p{0.3\textwidth}@{}}
\toprule
Role & Model & Where \\
\midrule
Planner & Qwen3.5-9B~\cite{team2025qwen3}, reasoning disabled & homes, warehouse, apartment \\
Second planner & Gemma 4 12B~\cite{gemma4} & replication in the apartment \\
Generalist prior & Jev~\cite{typesafe2026jev} (System One, version 1.14) & homes, apartment \\
Generalist prior & Gemini 3 Flash~\cite{comanici2025gemini} & BEHAVIOR-1K house \\
Retrieval embedder & Qwen3-Embedding-0.6B & retrieval and agentic lookup \\
Planner and perception & Qwen3-VL-32B-Instruct~\cite{team2025qwen3} & Franka DROID and GALAXEA R1 Pro \\
Skill policy & Cosmos 3 Nano Policy, post-trained on DROID~\cite{agarwal2026cosmos} & Franka DROID \\
Skills & generated by an agentic framework and called at runtime & GALAXEA R1 Pro \\
\bottomrule
\end{tabular}
\end{table}

% =====================================================================================================================
\subsection{Hardware}
\label{app:hardware}

\textbf{Franka DROID.} The arm is a Franka on the DROID platform, observed by a wrist camera and two exterior cameras. The skill policy is frozen and executes one short imperative command at a time, in the style of DROID task annotations (``take the lid off the pumpkin bucket'', ``put the candy corn bag next to the blue duck''). The planner acts through a small set of actions, each with a cost in arm time: \emph{look} (a close view of one object, about 15\,s), \emph{read} (transcribing a note or label, about 20\,s), \emph{scan} (the wrist camera sweeps the table, about 1\,min), \emph{inspect} (open a container and read its contents, about 1\,min), and \emph{execute} (one command to the policy). Notes and labels the robot reads enter the belief as labels, and a glance from the home pose provides partial evidence about what is visible.

\textbf{GALAXEA R1 Pro.} The mobile bimanual robot serves two roles in staged rooms: a cafe counter with a posted menu and pastries, and a dressing area with a clothing rack, a basket, and a person dressed for the weather. Its atomic skills are generated by an agentic framework and called at runtime by the same planner.

\textbf{Protocol.} Each trial has two stages, as in simulation. In the exploration stage the robot receives only its role, explores under a budget of eight to ten survey actions with either \rolevoi{} or a random order, and saves a record of what it found. In the execution stage the scene is restored, the record is checked against the cameras, and the robot receives the task request; it can no longer survey, and must act from its record. Every combination of task, explorer and memory form (in context, retrieval, test-time training) is run seven times, for 255 trials in total. Each task is scored on four steps, a quarter each, so step completion is the mean partial score, and whole-task completion is the fraction of trials that complete all four.

% =====================================================================================================================

\section{Additional results}
\label{app:results}

Each part opens with what the result adds to the main text and closes with the reading we take from it.

\subsection{Exploration}
\label{app:exploration}
\subsubsection{The two priors}

\begin{figure}[h]
\centering
\searchfig[width=0.6\textwidth]{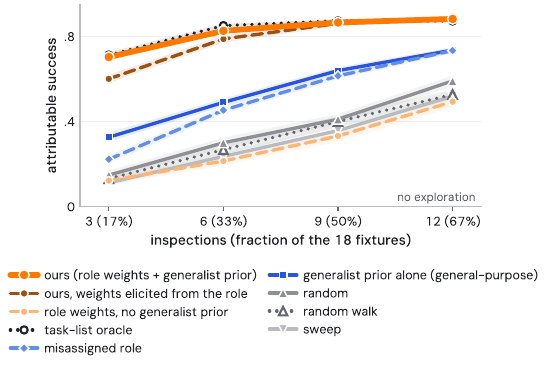}{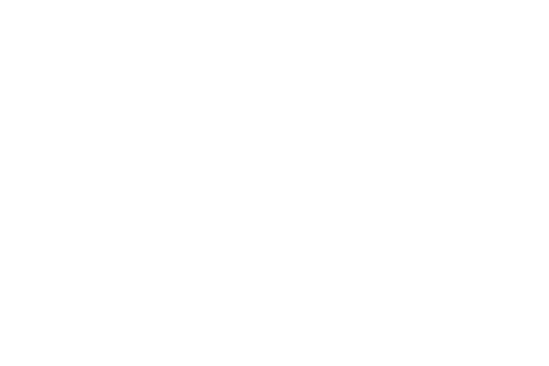}
\caption{\textbf{Every explorer in the near-miss homes.} Attributable success (y) against the inspection budget (x, of 18 fixtures). Orange: role weights with the generalist prior (ours), and the same with weights elicited from the role description; black dotted: the task-list \oracle{}; dark gray: the generalist prior alone; blue: a misassigned role; light grays: role weights without a prior, random, a random walk, a sweep. 36 houses; bands one standard error.}
\label{fig:hbudget_all}
\end{figure}

Fig.~\ref{fig:hbudget_all} separates the two priors in the near-miss homes. Role weights without the generalist prior do no better than random exploration, the generalist prior without role weights does better but stays far from the pair, and together they match the task-list \oracle{}. The interaction follows from the objective: the value of an inspection is the product of how much the categories it might reveal matter and how likely it is to reveal them, so neither factor can act without the other.

The same figure carries three controls. Weights elicited from the role description recover the table's gain from six inspections on; a misassigned role falls below the generalist prior alone; and the role stays within a few points of the \oracle{} at every budget.

Table~\ref{tab:typical} repeats the comparison in the typical homes, with the retrieval memory form at six inspections as a check that the ordering does not depend on holding the memory in context, and Table~\ref{tab:pairs} gives the differences between priors paired by home and role.

\input{tab_typical}
\input{tab_pairs}

\subsubsection{By role}
Table~\ref{tab:roles} breaks the results down by role. Every home role gains from its own weights at three inspections, most where its categories are kept away from where the generalist prior looks first; every warehouse picker gains once the site reaches 24 totes.

\input{tab_roles}

\subsubsection{A second planner}
Table~\ref{tab:planner2} repeats the budget sweep of the earlier six-home suite with Gemma~4~12B in place of Qwen3.5-9B. Under both planners the role-guided explorers lead the coverage baselines until the budget covers most of the home.

\input{tab_planner2}

\subsubsection{Where conditioning stops helping}
\input{tab_site}

The benefit of conditioning is bounded by two conditions, and the results mark both. The first is coverage: in the warehouse the gap closes as the inspections cover more of the totes and every explorer is level at full coverage (Table~\ref{tab:site}), and in the apartment, where six inspections cover six of eight places, every explorer that inspects reaches the same attributable success (Table~\ref{tab:apartment}). When the budget covers the site, acclimation reduces to consolidation.

The second is the accuracy of the generalist prior. The right panel of Fig.~\ref{fig:diag} relates the gain from the prior to its agreement with each site: under typical conventions the gain grows with agreement, and under arbitrary conventions it is near zero. A wrong prior is not free: in the apartment it halves put-back success (Table~\ref{tab:apartment}), because recognizing that an object is out of place requires knowing the convention, and the labels-only variant avoids the loss.

\begin{table}[h]
\centering\small
\caption{\drafttext{\textbf{The apartment, where the budget covers most of the site.} Six ReplicaCAD layouts, four roles, six inspections of eight places, arbitrary conventions with labels; mean $\pm$ standard deviation over deployments.}}
\label{tab:apartment}
\begin{tabular}{@{}lccc@{}}
\toprule
Explorer & Plain & Attributable & Put-back \\
\midrule
No exploration & 0.06$\pm$0.06 & 0.00$\pm$0.00 & 0.00 \\
\random{} & 0.39$\pm$0.12 & 0.33$\pm$0.08 & 0.36 \\
\rolevoi{}, labels only & 0.35$\pm$0.08 & 0.33$\pm$0.08 & 0.38 \\
\rolevoi{} with generalist prior & 0.34$\pm$0.09 & 0.31$\pm$0.06 & 0.18 \\
\roleeig{} with generalist prior & 0.32$\pm$0.09 & 0.29$\pm$0.07 & 0.18 \\
Planner chooses inspections in character & 0.25$\pm$0.06 & 0.24$\pm$0.05 & 0.04 \\
\bottomrule
\end{tabular}
\end{table}

The last row of Table~\ref{tab:apartment} is the planner itself choosing, in character, which places to open. It is the weakest explorer that inspects and almost never records an exception.

\subsubsection{A generalist prior in the simulated house}
\label{app:b1k_prior}

\begin{figure}[h]
\centering
\searchfig[width=0.5\textwidth]{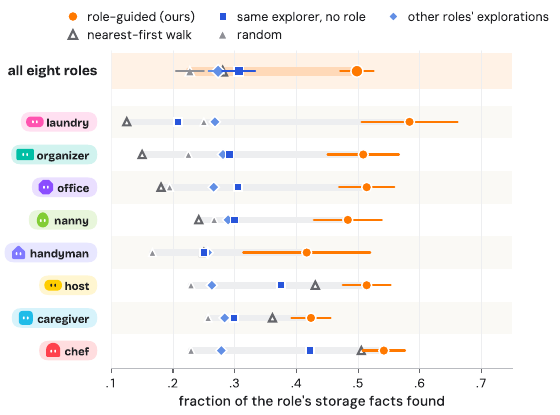}{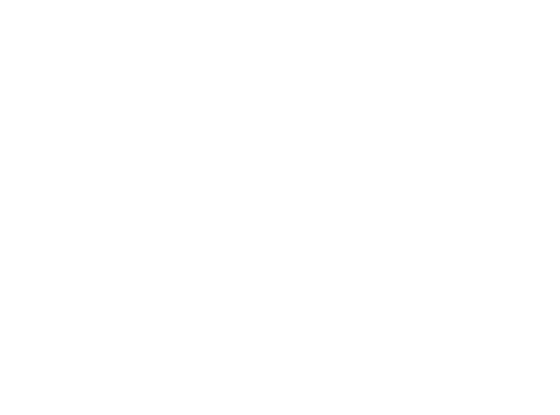}
\caption{\textbf{BEHAVIOR-1K with a generalist prior from Gemini.} Fraction of the role's storage facts found (x) with six of 23 places inspected, one row per role and the mean over roles on top; the uniform-prior counterpart is Fig.~\ref{fig:behavior}. Orange: role-guided exploration; blue: the same explorer without a role; gray: the other roles' explorations of the same house; triangles: a nearest-first walk; crosses: random. 24 households.}
\label{fig:b1k_gemini}
\end{figure}

\drafttext{Fig.~\ref{fig:b1k_gemini} repeats the BEHAVIOR-1K study of Fig.~\ref{fig:behavior} with a generalist prior from Gemini~\cite{comanici2025gemini} in place of the storage labels. With either prior, conditioning on the role finds more of the role's storage facts than every baseline, so the role complements the generalist prior rather than substituting for it. The two priors differ mainly in how strong simple coverage becomes. Under the generalist prior, a nearest-first walk from the kitchen nearly keeps pace for the chef, caregiver, and host, whose categories it reaches early, but falls far behind for roles whose categories lie across the house, such as laundry, the organizer, and the office worker.}

\subsubsection{Exceptions}
Put-back requests are answered almost only when exploration recorded the misplaced object (Fig.~\ref{fig:exceptions}, right). Coverage-based explorers see most of the strays but record none, since without a reference convention a lone misplaced object is indistinguishable from its category's storage location; role-guided exploration returns the most strays at every budget (left).

\subsection{Consolidation}
\label{app:consolidation_results}
Three experiments hold the explorations fixed and vary only what is kept and how.

\subsubsection{Ranking rules across memory forms}
\begin{figure}[h]
\centering
\searchfig[width=0.6\textwidth]{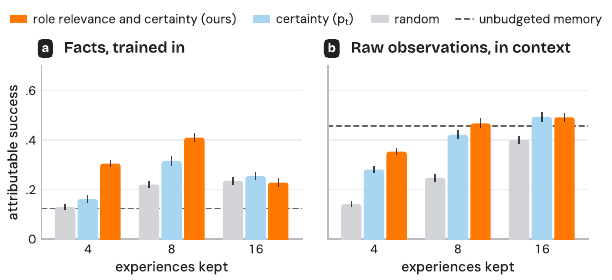}{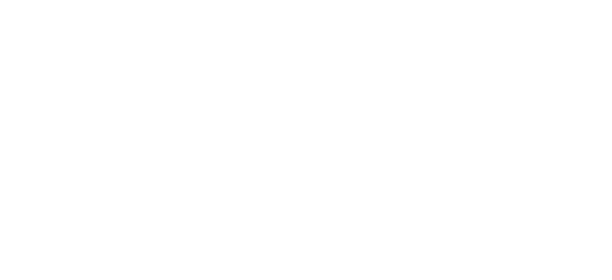}
\caption{\textbf{Consolidation across memory forms.} Attributable success (y) against the number of experiences kept (x), for facts trained into the weights and for raw observations held in context; facts in context are main-text Fig.~\ref{fig:budget}. Bars: ranked by role relevance and confidence (orange), by confidence alone (dark gray), at random (light gray), by a misassigned role's relevance (blue); dashed line: every candidate experience kept.}
\label{fig:consol3}
\end{figure}

Fig.~\ref{fig:consol3} repeats the memory-budget experiment of Fig.~\ref{fig:budget} for facts trained into the weights and for raw observations held in context. Ranking by role relevance and then confidence leads at small budgets in every form, and ranking by a misassigned role's relevance is no better than random.

Retaining everything is not optimal. The dashed lines in Fig.~\ref{fig:consol3} show the memory with every candidate experience. It falls below a role-ranked selection in every form, and far below it when the facts are trained into the weights, where every retained fact competes for the same parameters.

\subsubsection{Clutter}
\begin{figure}[h]
\centering
\begin{minipage}[t]{0.48\textwidth}\centering
\searchfig[width=\textwidth]{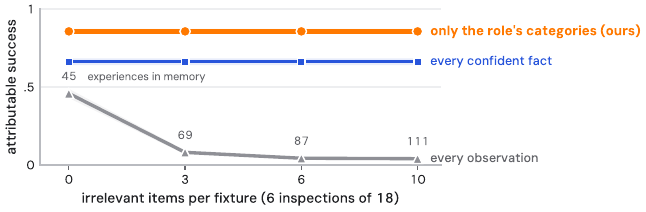}{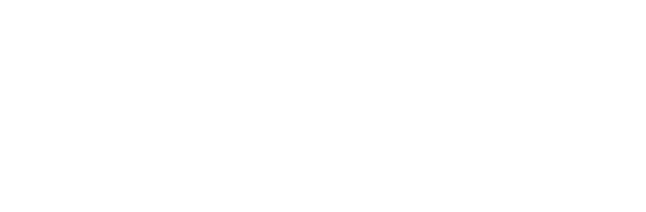}
\caption{\textbf{Clutter.} Attributable success (y) against irrelevant objects added per location (x), six inspections of 18. Lines: a memory of every observation, of confident facts, and of the role's facts only; numbers along the top line give that memory's size in experiences.}
\label{fig:clutter}
\end{minipage}\hfill
\begin{minipage}[t]{0.48\textwidth}\centering
\searchfig[width=\textwidth]{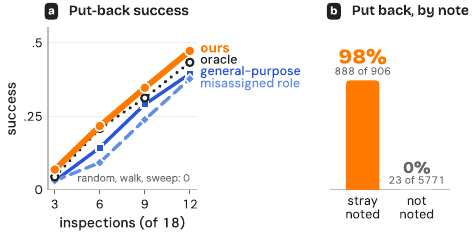}{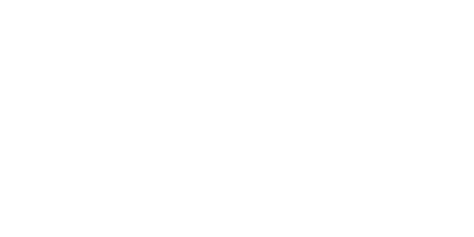}
\caption{\textbf{Exceptions.} Left: put-back success (y) against the inspection budget (x) per explorer, near-miss homes. Right: put-back success for strays that exploration noted and did not note, pooled over explorers.}
\label{fig:exceptions}
\end{minipage}
\end{figure}

Fig.~\ref{fig:clutter} adds irrelevant objects to every location. A memory of every observation outgrows what the planner can use and collapses; consolidating to confident facts holds, and keeping only the role's categories holds best. Abstracting observations into facts makes the memory insensitive to how much was seen, and filtering by role keeps it focused on what will be asked.

\subsubsection{Nine memory forms}
\begin{figure}[h]
\centering
\searchfig[width=0.55\textwidth]{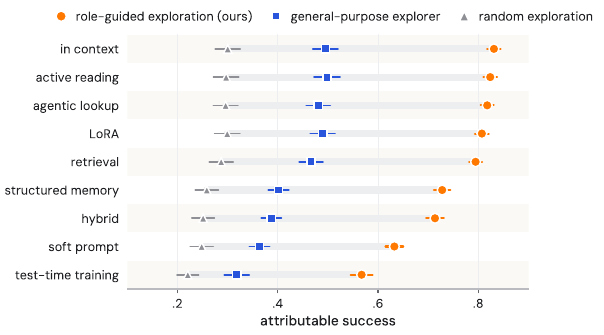}{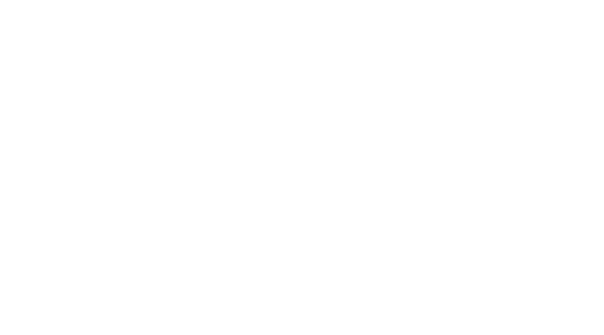}
\caption{\textbf{Nine memory forms.} Attributable success (x) per memory form (rows), from text in context to trained weights, for role-guided (orange) and random (gray) exploration of the same saved explorations: near-miss homes, six inspections, 18 sites, five roles. Mean $\pm$ one standard error over 90 scenes.}
\label{fig:forms}
\end{figure}

Fig.~\ref{fig:forms} rebuilds the same saved explorations into nine forms of planner specialization, from text in context to trained weights; the ordering between explorers holds under every form.

\subsection{Hardware}
\label{app:hw_results}
\subsubsection{By task and by cost}
The largest gains on hardware occur when a request depends on a detail that is easy to overlook: the mystery task requires having seen which duck is near the candy and the order task requires having read the menu's prices, and random exploration completes neither (Table~\ref{tab:real}). Test-time training gains least on both robots, as in simulation. The forms also differ in cost: the memory in context takes about 17\,GB of GPU memory and adds no measurable latency, retrieval about 1.5\,GB and up to a few seconds per request, and test-time training 70 to 79\,GB and up to minutes per request.

\subsection{Diagnostics}
\label{app:diagnostics}

\subsubsection{Calibration}
The left panel of Fig.~\ref{fig:diag} compares the predicted success $U(q)$ at the end of exploration with the success actually obtained on unseen requests. For the full explorer, prediction and outcome agree across the range; for role weights alone and a random walk, predictions are too low when confidence is low and too high when it is high. Calibration matters beyond diagnosis: a calibrated estimate of downstream success is what a robot would need to decide when to stop exploring or how to divide a budget among sites, and the objective provides it without access to the tasks.

\subsubsection{Sensitivity}
\begin{figure}[h]
\centering
\begin{minipage}[c]{0.55\textwidth}\centering
\searchfig[width=\textwidth]{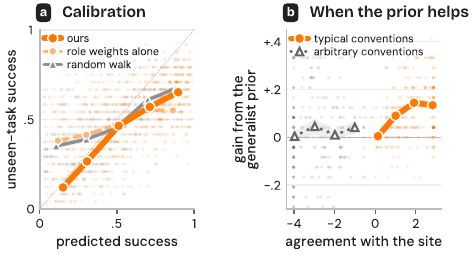}{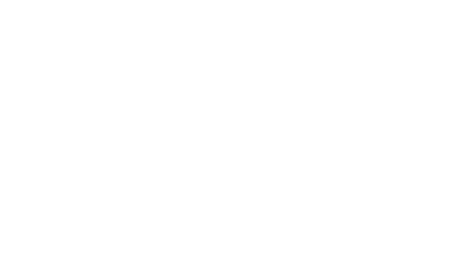}
\caption{\textbf{Diagnostics.} Left: success on unseen requests (y) against predicted success $U(q)$ at the end of exploration (x), one point per home, role and budget; lines are binned means per explorer. Right: gain from the generalist prior (y) against its agreement with the site (x), under typical and arbitrary conventions.}
\label{fig:diag}
\end{minipage}\hfill
\begin{minipage}[c]{0.4\textwidth}\centering
\captionof{table}{\drafttext{\textbf{Sensitivity.} Attributable success of role-guided exploration in the homes at six inspections, mean $\pm$ standard deviation.}}
\label{tab:sens}
\small
\begin{tabular}{@{}lccc@{}}
\toprule
$\rho\ \backslash\ \theta$ & 0.8 & 0.9 & 0.95 \\
\midrule
0.02 & 0.66$\pm$0.10 & 0.66$\pm$0.11 & 0.66$\pm$0.10 \\
0.05 & 0.66$\pm$0.10 & 0.68$\pm$0.10 & 0.67$\pm$0.10 \\
0.1 & 0.67$\pm$0.10 & 0.67$\pm$0.10 & 0.67$\pm$0.09 \\
\bottomrule
\end{tabular}
\end{minipage}
\end{figure}

Table~\ref{tab:sens} sweeps the two constants of the belief, the misplacement rate $\rho$ and the consolidation threshold $\theta$; attributable success moves by at most two points, so the results do not depend on tuning them.

%% file: tab_typical.tex
\begin{table}[h]
\centering\small
\caption{\textbf{Every explorer in the typical homes.} Attributable success by inspection budget (of 18 fixtures), 18 homes, memory in context with the window matched to the memory from six inspections on; the last column holds the memory in a retrieval store instead, at six inspections. Mean $\pm$ one standard error over scenes; bold marks the best explorer in each column. The near-miss homes are in Fig.~\ref{fig:hbudget_all}.}
\label{tab:typical}
\begin{tabular}{@{}lcccc@{\hspace{1.2em}}c@{}}
\toprule
 & \multicolumn{4}{c}{inspections, memory in context} & retrieval \\
\cmidrule(lr){2-5}\cmidrule(lr){6-6}
explorer & 3 & 6 & 9 & 12 & 6 \\
\midrule
\rolevoi{} (table weights) & 0.46{\tiny$\pm$0.02} & 0.59{\tiny$\pm$0.01} & 0.68{\tiny$\pm$0.02} & 0.78{\tiny$\pm$0.01} & \textbf{0.62{\tiny$\pm$0.01}} \\
\rolevoi{} (elicited weights) & 0.42{\tiny$\pm$0.02} & 0.58{\tiny$\pm$0.02} & 0.65{\tiny$\pm$0.01} & 0.75{\tiny$\pm$0.01} & -- \\
\roleeig{} & -- & 0.51{\tiny$\pm$0.02} & -- & -- & -- \\
\agentic{} & -- & 0.43{\tiny$\pm$0.02} & -- & -- & -- \\
task-list \oracle{} & \textbf{0.49{\tiny$\pm$0.02}} & \textbf{0.64{\tiny$\pm$0.01}} & \textbf{0.74{\tiny$\pm$0.01}} & \textbf{0.78{\tiny$\pm$0.01}} & -- \\
generalist prior alone & 0.23{\tiny$\pm$0.02} & 0.37{\tiny$\pm$0.02} & 0.54{\tiny$\pm$0.02} & 0.74{\tiny$\pm$0.01} & 0.59{\tiny$\pm$0.02} \\
misassigned role & 0.18{\tiny$\pm$0.02} & 0.33{\tiny$\pm$0.02} & 0.52{\tiny$\pm$0.02} & 0.74{\tiny$\pm$0.01} & -- \\
random walk & 0.15{\tiny$\pm$0.02} & 0.31{\tiny$\pm$0.02} & 0.42{\tiny$\pm$0.03} & 0.53{\tiny$\pm$0.02} & 0.53{\tiny$\pm$0.02} \\
sweep & 0.12{\tiny$\pm$0.01} & 0.25{\tiny$\pm$0.02} & 0.37{\tiny$\pm$0.02} & 0.49{\tiny$\pm$0.02} & 0.51{\tiny$\pm$0.02} \\
random & 0.15{\tiny$\pm$0.02} & 0.27{\tiny$\pm$0.02} & 0.39{\tiny$\pm$0.02} & 0.52{\tiny$\pm$0.02} & 0.53{\tiny$\pm$0.02} \\
no exploration & 0.00{\tiny$\pm$0.00} & 0.00{\tiny$\pm$0.00} & 0.00{\tiny$\pm$0.00} & 0.00{\tiny$\pm$0.00} & 0.36{\tiny$\pm$0.02} \\
\bottomrule
\end{tabular}
\end{table}

%% file: tab_pairs.tex
\begin{table}[h]
\centering\small
\caption{\textbf{Paired differences between priors.} Attributable success in the near-miss homes at six inspections, differences paired by home and role (90 pairs over 18 homes), with one standard error and the paired $t$-test $p$-value.}
\label{tab:pairs}
\begin{tabular}{@{}lrrr@{}}
\toprule
comparison & difference & SE & $p$ \\
\midrule
both priors $-$ generalist prior alone & +0.05 & 0.01 & $<10^{-3}$ \\
both priors $-$ role weights alone & +0.11 & 0.02 & $<10^{-3}$ \\
both priors $-$ random walk & +0.10 & 0.02 & $<10^{-3}$ \\
generalist prior alone $-$ role weights alone & +0.06 & 0.03 & 0.02 \\
generalist prior alone $-$ random walk & +0.05 & 0.02 & 0.00 \\
role weights alone $-$ random walk & -0.00 & 0.03 & 0.88 \\
\bottomrule
\end{tabular}
\end{table}

%% file: tab_roles.tex
\begin{table}[h]
\centering\small
\caption{\textbf{Results by role.} Attributable success per role. Left: the near-miss homes at 3 and 6 inspections, \rolevoi{} against the generalist prior alone and a random walk. Right: the warehouse pickers at 12 and 24 totes with six inspections, \rolevoi{} against uniform weights and random inspection. Mean $\pm$ one standard error over 18 sites.}
\label{tab:roles}
\begin{tabular}{@{}lcccccc@{}}
\toprule
 & \multicolumn{3}{c}{3 inspections} & \multicolumn{3}{c}{6 inspections} \\
\cmidrule(lr){2-4}\cmidrule(lr){5-7}
home role & \rolevoi{} & prior alone & walk & \rolevoi{} & prior alone & walk \\
\midrule
cook & \textbf{0.78{\tiny$\pm$0.02}} & 0.12{\tiny$\pm$0.03} & 0.29{\tiny$\pm$0.07} & \textbf{0.70{\tiny$\pm$0.05}} & 0.12{\tiny$\pm$0.02} & 0.59{\tiny$\pm$0.09} \\
cleaner & \textbf{0.76{\tiny$\pm$0.03}} & 0.30{\tiny$\pm$0.03} & 0.14{\tiny$\pm$0.05} & \textbf{0.53{\tiny$\pm$0.03}} & 0.37{\tiny$\pm$0.04} & 0.20{\tiny$\pm$0.04} \\
caregiver & \textbf{0.67{\tiny$\pm$0.04}} & 0.38{\tiny$\pm$0.05} & 0.07{\tiny$\pm$0.04} & \textbf{0.67{\tiny$\pm$0.05}} & 0.30{\tiny$\pm$0.04} & 0.15{\tiny$\pm$0.06} \\
handyman & \textbf{0.84{\tiny$\pm$0.02}} & 0.68{\tiny$\pm$0.04} & 0.19{\tiny$\pm$0.09} & \textbf{0.74{\tiny$\pm$0.03}} & 0.63{\tiny$\pm$0.05} & 0.24{\tiny$\pm$0.08} \\
host & \textbf{0.46{\tiny$\pm$0.03}} & 0.10{\tiny$\pm$0.03} & 0.16{\tiny$\pm$0.03} & \textbf{0.73{\tiny$\pm$0.03}} & 0.19{\tiny$\pm$0.03} & 0.33{\tiny$\pm$0.04} \\
\midrule
 & \multicolumn{3}{c}{12 totes} & \multicolumn{3}{c}{24 totes} \\
\cmidrule(lr){2-4}\cmidrule(lr){5-7}
warehouse picker & \rolevoi{} & uniform & random & \rolevoi{} & uniform & random \\
\midrule
grocery & \textbf{0.47{\tiny$\pm$0.06}} & 0.40{\tiny$\pm$0.07} & 0.30{\tiny$\pm$0.05} & \textbf{0.41{\tiny$\pm$0.06}} & 0.34{\tiny$\pm$0.05} & 0.19{\tiny$\pm$0.05} \\
hardware & \textbf{0.42{\tiny$\pm$0.08}} & 0.34{\tiny$\pm$0.07} & 0.19{\tiny$\pm$0.05} & \textbf{0.39{\tiny$\pm$0.08}} & 0.26{\tiny$\pm$0.05} & 0.17{\tiny$\pm$0.07} \\
housewares & \textbf{0.40{\tiny$\pm$0.06}} & 0.38{\tiny$\pm$0.07} & 0.18{\tiny$\pm$0.03} & \textbf{0.41{\tiny$\pm$0.06}} & 0.21{\tiny$\pm$0.05} & 0.16{\tiny$\pm$0.05} \\
leisure & 0.44{\tiny$\pm$0.06} & \textbf{0.49{\tiny$\pm$0.08}} & 0.39{\tiny$\pm$0.09} & \textbf{0.47{\tiny$\pm$0.08}} & 0.35{\tiny$\pm$0.08} & 0.07{\tiny$\pm$0.04} \\
\bottomrule
\end{tabular}
\end{table}

%% file: tab_planner2.tex
\begin{table}[h]
\centering\small
\caption{\textbf{A second planner.} Plain success in the earlier six-home suite with Qwen3.5-9B and with Gemma~4~12B as the planner, by inspection budget; roles and text memory forms pooled. Mean $\pm$ standard deviation over the six homes. The ordering of explorers is the same under both planners.}
\label{tab:planner2}
\begin{tabular}{@{}lcccc@{\hspace{1.5em}}cccc@{}}
\toprule
 & \multicolumn{4}{c}{Qwen3.5-9B} & \multicolumn{4}{c}{Gemma 4 12B} \\
\cmidrule(lr){2-5}\cmidrule(lr){6-9}
explorer & 3 & 4 & 6 & 8 & 3 & 4 & 6 & 8 \\
\midrule
\rolevoi{} & 0.29{\tiny$\pm$0.06} & 0.35{\tiny$\pm$0.04} & 0.45{\tiny$\pm$0.06} & 0.50{\tiny$\pm$0.07} & 0.29{\tiny$\pm$0.05} & 0.34{\tiny$\pm$0.05} & 0.46{\tiny$\pm$0.08} & 0.54{\tiny$\pm$0.10} \\
\roleeig{} & 0.30{\tiny$\pm$0.03} & 0.32{\tiny$\pm$0.06} & 0.47{\tiny$\pm$0.08} & 0.50{\tiny$\pm$0.07} & 0.29{\tiny$\pm$0.03} & 0.32{\tiny$\pm$0.05} & 0.49{\tiny$\pm$0.09} & 0.54{\tiny$\pm$0.10} \\
task-list \oracle{} & 0.28{\tiny$\pm$0.05} & 0.35{\tiny$\pm$0.07} & 0.43{\tiny$\pm$0.05} & 0.49{\tiny$\pm$0.06} & 0.29{\tiny$\pm$0.04} & 0.34{\tiny$\pm$0.06} & 0.46{\tiny$\pm$0.07} & 0.54{\tiny$\pm$0.10} \\
sweep & 0.21{\tiny$\pm$0.08} & 0.27{\tiny$\pm$0.09} & 0.39{\tiny$\pm$0.06} & 0.50{\tiny$\pm$0.08} & 0.22{\tiny$\pm$0.08} & 0.28{\tiny$\pm$0.09} & 0.39{\tiny$\pm$0.10} & 0.54{\tiny$\pm$0.10} \\
random & 0.21{\tiny$\pm$0.06} & 0.26{\tiny$\pm$0.05} & 0.39{\tiny$\pm$0.08} & 0.50{\tiny$\pm$0.07} & 0.21{\tiny$\pm$0.06} & 0.28{\tiny$\pm$0.06} & 0.43{\tiny$\pm$0.12} & 0.54{\tiny$\pm$0.10} \\
no exploration & 0.07{\tiny$\pm$0.06} & 0.07{\tiny$\pm$0.06} & 0.07{\tiny$\pm$0.06} & 0.07{\tiny$\pm$0.06} & 0.07{\tiny$\pm$0.06} & 0.07{\tiny$\pm$0.06} & 0.07{\tiny$\pm$0.06} & 0.07{\tiny$\pm$0.06} \\
\bottomrule
\end{tabular}
\end{table}

%% file: tab_site.tex
% generated by make_tab_site.py
\begin{table}[h]
\centering\small
\caption{\drafttext{\textbf{Values plotted in Fig.~\ref{fig:site}.} Plain planning success, mean $\pm$ one standard error over scenes; bold marks the best explorer in each column. Left: the warehouse at six inspections as the site grows (18 sites); the column header is the fraction of totes inspected. Right: the homes against the inspection budget, pooled over typical and near-miss exception placements (36 houses each).}}
\label{tab:site}
\begin{tabular}{@{}lccccc@{}}
\toprule
warehouse, inspected & 25\% & 33\% & 50\% & 67\% & 100\% \\
\midrule
\rolevoi{} (ours) & \textbf{0.43{\tiny$\pm$0.04}} & 0.47{\tiny$\pm$0.03} & \textbf{0.45{\tiny$\pm$0.03}} & 0.53{\tiny$\pm$0.04} & 0.75{\tiny$\pm$0.03} \\
task-list \oracle{} & 0.37{\tiny$\pm$0.03} & \textbf{0.47{\tiny$\pm$0.03}} & 0.41{\tiny$\pm$0.03} & 0.53{\tiny$\pm$0.04} & 0.75{\tiny$\pm$0.03} \\
general-purpose (uniform weights) & 0.30{\tiny$\pm$0.03} & 0.39{\tiny$\pm$0.03} & 0.42{\tiny$\pm$0.03} & 0.48{\tiny$\pm$0.03} & 0.73{\tiny$\pm$0.03} \\
misassigned role & 0.13{\tiny$\pm$0.02} & 0.24{\tiny$\pm$0.03} & 0.29{\tiny$\pm$0.03} & 0.49{\tiny$\pm$0.04} & \textbf{0.76{\tiny$\pm$0.03}} \\
random & 0.15{\tiny$\pm$0.03} & 0.20{\tiny$\pm$0.03} & 0.30{\tiny$\pm$0.03} & \textbf{0.56{\tiny$\pm$0.03}} & 0.74{\tiny$\pm$0.03} \\
sweep & 0.12{\tiny$\pm$0.02} & 0.27{\tiny$\pm$0.03} & 0.30{\tiny$\pm$0.03} & 0.49{\tiny$\pm$0.04} & 0.74{\tiny$\pm$0.03} \\
\bottomrule
\end{tabular}\hspace{1.5em}
\begin{tabular}{@{}lcccc@{}}
\toprule
homes, inspected & 17\% & 33\% & 50\% & 67\% \\
\midrule
\rolevoi{} (ours) & 0.67{\tiny$\pm$0.01} & 0.74{\tiny$\pm$0.01} & 0.79{\tiny$\pm$0.01} & \textbf{0.83{\tiny$\pm$0.01}} \\
task-list \oracle{} & \textbf{0.68{\tiny$\pm$0.01}} & \textbf{0.77{\tiny$\pm$0.01}} & \textbf{0.81{\tiny$\pm$0.01}} & 0.82{\tiny$\pm$0.01} \\
generalist prior alone & 0.59{\tiny$\pm$0.01} & 0.66{\tiny$\pm$0.01} & 0.72{\tiny$\pm$0.01} & 0.78{\tiny$\pm$0.01} \\
misassigned role & 0.52{\tiny$\pm$0.01} & 0.61{\tiny$\pm$0.01} & 0.71{\tiny$\pm$0.01} & 0.78{\tiny$\pm$0.01} \\
random walk & 0.45{\tiny$\pm$0.01} & 0.51{\tiny$\pm$0.01} & 0.58{\tiny$\pm$0.01} & 0.64{\tiny$\pm$0.01} \\
sweep & 0.42{\tiny$\pm$0.01} & 0.51{\tiny$\pm$0.01} & 0.58{\tiny$\pm$0.01} & 0.66{\tiny$\pm$0.01} \\
\bottomrule
\end{tabular}
\end{table}

%% file: full_paper.bbl
\begin{thebibliography}{59}
\providecommand{\natexlab}[1]{#1}
\providecommand{\url}[1]{\texttt{#1}}
\expandafter\ifx\csname urlstyle\endcsname\relax
  \providecommand{\doi}[1]{doi: #1}\else
  \providecommand{\doi}{doi: \begingroup \urlstyle{rm}\Url}\fi

\bibitem[Agarwal et~al.(2026)Agarwal, Ali, Allen, Antolini, Aubame, Azzolini, Bai, Bala, Balaji, Bapst, et~al.]{agarwal2026cosmos}
Niket Agarwal, Arslan Ali, Jon Allen, Martin Antolini, Adeline Aubame, Alisson Azzolini, Junjie Bai, Maciej Bala, Yogesh Balaji, Josh Bapst, et~al.
\newblock Cosmos 3: Omnimodal world models for physical ai.
\newblock \emph{arXiv preprint arXiv:2606.02800}, 2026.

\bibitem[Ahn et~al.(2022)Ahn, Brohan, Brown, et~al.]{ahn2022saycan}
Michael Ahn, Anthony Brohan, Noah Brown, et~al.
\newblock Do as {I} can, not as {I} say: grounding language in robotic affordances.
\newblock In \emph{Conference on Robot Learning}, 2022.

\bibitem[Almeida and {TypeSafe AI}(2026)]{typesafe2026jev}
Diogo Almeida and {TypeSafe AI}.
\newblock Introducing system one models \& jev.
\newblock \url{https://typesafe.ai/blog/introducing-system-one-models-and-jev}, sep 2026.
\newblock Accessed: 2026-12-04.

\bibitem[Aydemir et~al.(2013)Aydemir, Pronobis, G{\"o}belbecker, and Jensfelt]{aydemir2013active}
Alper Aydemir, Andrzej Pronobis, Moritz G{\"o}belbecker, and Patric Jensfelt.
\newblock Active visual object search in unknown environments using uncertain semantics.
\newblock \emph{IEEE Transactions on Robotics}, 29\penalty0 (4):\penalty0 986--1002, 2013.
\newblock \doi{10.1109/TRO.2013.2256686}.

\bibitem[Bajcsy(1988)]{bajcsy1988active}
Ruzena Bajcsy.
\newblock Active perception.
\newblock \emph{Proceedings of the IEEE}, 76\penalty0 (8):\penalty0 966--1005, 1988.

\bibitem[Barros et~al.(2026)Barros, Kerzel, Weber, and Wermter]{barros2026make}
Mariana da~Silva Barros, Matthias Kerzel, Cornelius Weber, and Stefan Wermter.
\newblock When to make a decision: Task-sufficient active perception for mobile manipulator robots.
\newblock \emph{arXiv preprint arXiv:2610.23891}, 2026.

\bibitem[Brown et~al.(2020)Brown, Mann, Ryder, et~al.]{brown2020language}
Tom Brown, Benjamin Mann, Nick Ryder, et~al.
\newblock Language models are few-shot learners.
\newblock In \emph{Advances in Neural Information Processing Systems}, 2020.

\bibitem[Chaplot et~al.(2020{\natexlab{a}})Chaplot, Gandhi, Gupta, and Salakhutdinov]{chaplot2020object}
Devendra~Singh Chaplot, Dhiraj Gandhi, Abhinav Gupta, and Ruslan Salakhutdinov.
\newblock Object goal navigation using goal-oriented semantic exploration.
\newblock In \emph{Advances in Neural Information Processing Systems}, 2020{\natexlab{a}}.

\bibitem[Chaplot et~al.(2020{\natexlab{b}})Chaplot, Gandhi, Gupta, Gupta, and Salakhutdinov]{chaplot2020learning}
Devendra~Singh Chaplot, Dhiraj Gandhi, Saurabh Gupta, Abhinav Gupta, and Ruslan Salakhutdinov.
\newblock Learning to explore using active neural {SLAM}.
\newblock In \emph{International Conference on Learning Representations (ICLR)}, 2020{\natexlab{b}}.

\bibitem[Chen et~al.(2026)Chen, Liu, Zhang, Prabhakar, Liu, Heinecke, Savarese, Zhong, and Xiong]{chen2026test}
Arthur Chen, Zuxin Liu, Jianguo Zhang, Akshara Prabhakar, Zhiwei Liu, Shelby Heinecke, Silvio Savarese, Victor Zhong, and Caiming Xiong.
\newblock Test-time adaptation for llm agents via environment interaction.
\newblock In \emph{International Conference on Learning Representations}, volume 2026, pages 39256--39288, 2026.

\bibitem[Chen et~al.(2023)Chen, Xia, Ichter, Rao, Gopalakrishnan, Ryoo, Stone, and Kappler]{chen2023nlmap}
Boyuan Chen, Fei Xia, Brian Ichter, Kanishka Rao, Keerthana Gopalakrishnan, Michael~S. Ryoo, Austin Stone, and Daniel Kappler.
\newblock Open-vocabulary queryable scene representations for real world planning.
\newblock In \emph{IEEE International Conference on Robotics and Automation (ICRA)}, pages 11509--11522, 2023.
\newblock \doi{10.1109/ICRA48891.2023.10161534}.

\bibitem[Comanici et~al.(2025)]{comanici2025gemini}
Gheorghe Comanici et~al.
\newblock Gemini 2.5: Pushing the frontier with advanced reasoning, multimodality, long context, and next generation agentic capabilities.
\newblock \emph{arXiv preprint arXiv:2507.06261}, 2025.

\bibitem[Dao et~al.(2026)Dao, Ganai, Abukhadra, Sridhar, Nasr~Azadani, Luo, Barrett, Wu, Finn, and Pavone]{dao2026direct}
Jadelynn Dao, Milan Ganai, Yasmina Abukhadra, Ajay Sridhar, Mozhgan Nasr~Azadani, Katie Luo, Clark Barrett, Jiajun Wu, Chelsea Finn, and Marco Pavone.
\newblock {DIRECT}: When and where should you allocate test-time compute in embodied planners?
\newblock In \emph{Conference on Robot Learning (CoRL)}, 2026.
\newblock arXiv:2606.12402.

\bibitem[Dawid and Skene(1979)]{dawid1979maximum}
A.~P. Dawid and A.~M. Skene.
\newblock Maximum likelihood estimation of observer error-rates using the {EM} algorithm.
\newblock \emph{Journal of the Royal Statistical Society. Series C (Applied Statistics)}, 28\penalty0 (1):\penalty0 20--28, 1979.
\newblock \doi{10.2307/2346806}.

\bibitem[Dhakal et~al.(2023)Dhakal, Talukder, and Stein]{dhakal2023anticipatory}
Roshan Dhakal, Md~Ridwan~Hossain Talukder, and Gregory~J. Stein.
\newblock Anticipatory planning: Improving long-lived planning by estimating expected cost of future tasks.
\newblock In \emph{IEEE International Conference on Robotics and Automation (ICRA)}, pages 11538--11545, 2023.
\newblock \doi{10.1109/ICRA48891.2023.10160260}.

\bibitem[Dorbala et~al.(2024)Dorbala, Mullen, and Manocha]{dorbala2024cat}
Vishnu~Sashank Dorbala, James~F. Mullen, and Dinesh Manocha.
\newblock Can an embodied agent find your ``cat-shaped mug''? {LLM}-based zero-shot object navigation.
\newblock \emph{IEEE Robotics and Automation Letters}, 9\penalty0 (5):\penalty0 4083--4090, 2024.

\bibitem[Eyuboglu et~al.(2026)Eyuboglu, Ehrlich, Arora, Guha, Zinsley, Liu, Rudra, Zou, Mirhoseini, and Re]{eyuboglu2026cartridges}
Sabri Eyuboglu, Ryan~Saul Ehrlich, Simran Arora, Neel Guha, Dylan Zinsley, Emily~Ruoyu Liu, Atri Rudra, James Zou, Azalia Mirhoseini, and Christopher Re.
\newblock Cartridges: Lightweight and general-purpose long context representations via self-study.
\newblock In \emph{The Fourteenth International Conference on Learning Representations}, 2026.

\bibitem[Ganai et~al.(2026)Ganai, Luo, Frey, Barrett, and Pavone]{ganai2026bootstrapping}
Milan Ganai, Katie Luo, Jonas Frey, Clark Barrett, and Marco Pavone.
\newblock Self-supervised bootstrapping of action-predictive embodied reasoning.
\newblock In \emph{Robotics: Science and Systems (RSS)}, 2026.
\newblock arXiv:2602.08167.

\bibitem[Gu et~al.(2024)Gu, Kuwajerwala, Morin, Jatavallabhula, Sen, Agarwal, Rivera, Paul, Ellis, Chellappa, et~al.]{gu2024conceptgraphs}
Qiao Gu, Ali Kuwajerwala, Sacha Morin, Krishna~Murthy Jatavallabhula, Bipasha Sen, Aditya Agarwal, Corban Rivera, William Paul, Kirsty Ellis, Rama Chellappa, et~al.
\newblock Conceptgraphs: Open-vocabulary 3d scene graphs for perception and planning.
\newblock In \emph{2024 IEEE International Conference on Robotics and Automation (ICRA)}, pages 5021--5028. IEEE, 2024.

\bibitem[Howard(1966)]{howard1966information}
Ronald~A Howard.
\newblock Information value theory.
\newblock \emph{IEEE Transactions on systems science and cybernetics}, 2\penalty0 (1):\penalty0 22--26, 1966.

\bibitem[Hu et~al.(2022)Hu, yelong shen, Wallis, Allen-Zhu, Li, Wang, Wang, and Chen]{hu2022lora}
Edward~J Hu, yelong shen, Phillip Wallis, Zeyuan Allen-Zhu, Yuanzhi Li, Shean Wang, Lu~Wang, and Weizhu Chen.
\newblock Lo{RA}: Low-rank adaptation of large language models.
\newblock In \emph{International Conference on Learning Representations}, 2022.

\bibitem[Huang et~al.(2022)Huang, Xia, Xiao, et~al.]{huang2022inner}
Wenlong Huang, Fei Xia, Ted Xiao, et~al.
\newblock Inner monologue: Embodied reasoning through planning with language models.
\newblock In \emph{Conference on Robot Learning (CoRL)}, 2022.

\bibitem[Kapfer et~al.(2025)Kapfer, Stine, Narasimhan, Mentzel, and Candès]{marlowe2025}
Craig Kapfer, Kurt Stine, Balasubramanian Narasimhan, Christopher Mentzel, and Emmanuel Candès.
\newblock Marlowe: Stanford's gpu-based computational instrument.
\newblock Zenodo, 2025.

\bibitem[Kollar and Roy(2009)]{kollar2009utilizing}
Thomas Kollar and Nicholas Roy.
\newblock Utilizing object-object and object-scene context when planning to find things.
\newblock In \emph{2009 IEEE International Conference on Robotics and Automation}, pages 2168--2173. IEEE, 2009.

\bibitem[Lester et~al.(2021)Lester, Al-Rfou, and Constant]{lester2021power}
Brian Lester, Rami Al-Rfou, and Noah Constant.
\newblock The power of scale for parameter-efficient prompt tuning.
\newblock In \emph{Conference on Empirical Methods in Natural Language Processing (EMNLP)}, pages 3045--3059, 2021.
\newblock \doi{10.18653/v1/2021.emnlp-main.243}.

\bibitem[Lewis et~al.(2020)Lewis, Perez, Piktus, et~al.]{lewis2020retrieval}
Patrick Lewis, Ethan Perez, Aleksandra Piktus, et~al.
\newblock Retrieval-augmented generation for knowledge-intensive {NLP} tasks.
\newblock In \emph{Advances in Neural Information Processing Systems}, 2020.

\bibitem[Li et~al.(2024)Li, Zhang, Wong, Gokmen, Srivastava, et~al.]{li2024behavior}
Chengshu Li, Ruohan Zhang, Josiah Wong, Cem Gokmen, Sanjana Srivastava, et~al.
\newblock {BEHAVIOR-1K}: A human-centered, embodied {AI} benchmark with 1,000 everyday activities and realistic simulation.
\newblock \emph{arXiv preprint arXiv:2403.09227}, 2024.

\bibitem[Liang et~al.(2023)Liang, Huang, Xia, Xu, Hausman, Ichter, Florence, and Zeng]{liang2023code}
Jacky Liang, Wenlong Huang, Fei Xia, Peng Xu, Karol Hausman, Brian Ichter, Pete Florence, and Andy Zeng.
\newblock Code as policies: language model programs for embodied control.
\newblock In \emph{IEEE International Conference on Robotics and Automation}, 2023.

\bibitem[Lin et~al.(2025)Lin, Berges, Chen, Yih, Ghosh, and Oguz]{lin2025activereading}
Jessy Lin, Vincent-Pierre Berges, Xilun Chen, Wen-Tau Yih, Gargi Ghosh, and Barlas Oguz.
\newblock Learning facts at scale with active reading.
\newblock \emph{arXiv preprint arXiv:2508.09494}, 2025.

\bibitem[Lindley(1956)]{lindley1956measure}
Dennis~V Lindley.
\newblock On a measure of the information provided by an experiment.
\newblock \emph{The Annals of Mathematical Statistics}, 27\penalty0 (4):\penalty0 986--1005, 1956.

\bibitem[Liu et~al.(2023)Liu, Zhu, Gao, Feng, Liu, Zhu, and Stone]{liu2023libero}
Bo~Liu, Yifeng Zhu, Chongkai Gao, Yihao Feng, Qiang Liu, Yuke Zhu, and Peter Stone.
\newblock {LIBERO}: Benchmarking knowledge transfer for lifelong robot learning.
\newblock In \emph{Advances in Neural Information Processing Systems (NeurIPS)}, 2023.

\bibitem[Mendonca et~al.(2021)Mendonca, Rybkin, Daniilidis, Hafner, and Pathak]{mendonca2021discovering}
Russell Mendonca, Oleh Rybkin, Kostas Daniilidis, Danijar Hafner, and Deepak Pathak.
\newblock Discovering and achieving goals via world models.
\newblock In \emph{Advances in Neural Information Processing Systems (NeurIPS)}, pages 24379--24391, 2021.

\bibitem[Nagami et~al.(2026)Nagami, Chen, Yu, Shorinwa, Adang, Dougherty, Cristofalo, and Schwager]{nagami2026vista}
Keiko Nagami, Timothy Chen, Javier Yu, Ola Shorinwa, Maximilian Adang, Carlyn Dougherty, Eric Cristofalo, and Mac Schwager.
\newblock Vista: Open-vocabulary, task-relevant robot exploration with online semantic gaussian splatting.
\newblock \emph{IEEE Robotics and Automation Letters}, 2026.

\bibitem[Packer et~al.(2023)Packer, Wooders, Lin, Fang, Patil, Stoica, and Gonzalez]{packer2023memgpt}
Charles Packer, Sarah Wooders, Kevin Lin, Vivian Fang, Shishir~G Patil, Ion Stoica, and Joseph~E Gonzalez.
\newblock Memgpt: Towards llms as operating systems.
\newblock \emph{arXiv preprint arXiv:2310.08560}, 2023.

\bibitem[Parisi et~al.(2021)Parisi, Dean, Pathak, and Gupta]{parisi2021interesting}
Simone Parisi, Victoria Dean, Deepak Pathak, and Abhinav Gupta.
\newblock Interesting object, curious agent: Learning task-agnostic exploration.
\newblock In \emph{Advances in Neural Information Processing Systems}, 2021.

\bibitem[Park et~al.(2023)Park, O'Brien, Cai, Morris, Liang, and Bernstein]{park2023generative}
Joon~Sung Park, Joseph O'Brien, Carrie~J. Cai, Meredith~Ringel Morris, Percy Liang, and Michael~S. Bernstein.
\newblock Generative agents: Interactive simulacra of human behavior.
\newblock In \emph{ACM Symposium on User Interface Software and Technology (UIST)}, 2023.

\bibitem[Pathak et~al.(2017)Pathak, Agrawal, Efros, and Darrell]{pathak2017curiosity}
Deepak Pathak, Pulkit Agrawal, Alexei~A. Efros, and Trevor Darrell.
\newblock Curiosity-driven exploration by self-supervised prediction.
\newblock In \emph{International Conference on Machine Learning (ICML)}, volume~70 of \emph{Proceedings of Machine Learning Research}, pages 2778--2787, 2017.

\bibitem[Ramakrishnan et~al.(2021)Ramakrishnan, Jayaraman, and Grauman]{ramakrishnan2021exploration}
Santhosh~K. Ramakrishnan, Dinesh Jayaraman, and Kristen Grauman.
\newblock An exploration of embodied visual exploration.
\newblock \emph{International Journal of Computer Vision}, 129:\penalty0 1616--1649, 2021.

\bibitem[Ren et~al.(2024)Ren, Clark, Dixit, Itkina, Majumdar, and Sadigh]{ren2024explore}
Allen~Z Ren, Jaden Clark, Anushri Dixit, Masha Itkina, Anirudha Majumdar, and Dorsa Sadigh.
\newblock Explore until confident: efficient exploration for embodied question answering.
\newblock In \emph{Robotics: Science and Systems}, 2024.

\bibitem[Samuel et~al.(2026)Samuel, Ursekar, Kalmath, Shanker, Chatrath, and Xue]{samuel2026studying}
Vinay Samuel, Varun Ursekar, Vijay~S Kalmath, Apaar Shanker, Veronica Chatrath, and Yuan Xue.
\newblock Studying without a syllabus: Task-agnostic environment preprocessing.
\newblock \emph{arXiv preprint arXiv:2609.10824}, 2026.

\bibitem[Sarch et~al.(2023)Sarch, Wu, Tarr, and Fragkiadaki]{sarch2023helper}
Gabriel Sarch, Yue Wu, Michael~J Tarr, and Katerina Fragkiadaki.
\newblock Open-ended instructable embodied agents with memory-augmented large language models.
\newblock In \emph{Findings of EMNLP}, 2023.

\bibitem[Sekar et~al.(2020)Sekar, Rybkin, Daniilidis, Abbeel, Hafner, and Pathak]{sekar2020planning}
Ramanan Sekar, Oleh Rybkin, Kostas Daniilidis, Pieter Abbeel, Danijar Hafner, and Deepak Pathak.
\newblock Planning to explore via self-supervised world models.
\newblock In \emph{International Conference on Machine Learning (ICML)}, 2020.

\bibitem[Stachniss et~al.(2005)Stachniss, Grisetti, and Burgard]{stachniss2005information}
Cyrill Stachniss, Giorgio Grisetti, and Wolfram Burgard.
\newblock Information gain-based exploration using rao-blackwellized particle filters.
\newblock In \emph{Robotics: Science and systems}, volume~2, pages 65--72, 2005.

\bibitem[Stone(1975)]{stone1975theory}
Lawrence~D. Stone.
\newblock \emph{Theory of Optimal Search}.
\newblock Mathematics in Science and Engineering. Academic Press, New York, 1975.

\bibitem[Sun et~al.(2020)Sun, Wang, Liu, Miller, Efros, and Hardt]{sun2020test}
Yu~Sun, Xiaolong Wang, Zhuang Liu, John Miller, Alexei Efros, and Moritz Hardt.
\newblock Test-time training with self-supervision for generalization under distribution shifts.
\newblock In \emph{International conference on machine learning}, pages 9229--9248. PMLR, 2020.

\bibitem[Szot et~al.(2021)Szot, Clegg, Undersander, Wijmans, Zhao, Turner, Maestre, Mukadam, Chaplot, Maksymets, et~al.]{szot2021habitat}
Andrew Szot, Alexander Clegg, Eric Undersander, Erik Wijmans, Yili Zhao, John Turner, Noah Maestre, Mustafa Mukadam, Devendra~Singh Chaplot, Oleksandr Maksymets, et~al.
\newblock Habitat 2.0: Training home assistants to rearrange their habitat.
\newblock \emph{Advances in neural information processing systems}, 34:\penalty0 251--266, 2021.

\bibitem[Tao et~al.(2024)Tao, Xiang, Shukla, Qin, Hinrichsen, Yuan, Bao, Lin, Liu, Chan, et~al.]{tao2024maniskill3}
Stone Tao, Fanbo Xiang, Arth Shukla, Yuzhe Qin, Xander Hinrichsen, Xiaodi Yuan, Chen Bao, Xinsong Lin, Yulin Liu, Tse-kai Chan, et~al.
\newblock Maniskill3: Gpu parallelized robotics simulation and rendering for generalizable embodied ai.
\newblock \emph{arXiv preprint arXiv:2410.00425}, 2024.

\bibitem[Team et~al.(2026)Team, Abd, Aggarwal, Algayres, Andreev, Bachem, Ballantyne, Brick, C{\u{a}}rbune, Casbon, et~al.]{gemma4}
Gemma Team, Sherif~El Abd, Vaibhav Aggarwal, Robin Algayres, Alek Andreev, Olivier Bachem, Ian Ballantyne, Cormac Brick, Victor C{\u{a}}rbune, Michelle Casbon, et~al.
\newblock Gemma 4 technical report.
\newblock \emph{arXiv preprint arXiv:2607.02770}, 2026.

\bibitem[Team et~al.(2025)]{team2025qwen3}
Qwen Team et~al.
\newblock Qwen3 technical report.
\newblock \emph{arXiv preprint arXiv:2505.09388}, 6\penalty0 (7):\penalty0 13, 2025.

\bibitem[Thrun and Mitchell(1995)]{thrun1995lifelong}
Sebastian Thrun and Tom~M Mitchell.
\newblock Lifelong robot learning.
\newblock \emph{Robotics and Autonomous Systems}, 15\penalty0 (1-2):\penalty0 25--46, 1995.

\bibitem[Thrun et~al.(2005)Thrun, Burgard, and Fox]{thrun2005probabilistic}
Sebastian Thrun, Wolfram Burgard, and Dieter Fox.
\newblock \emph{Probabilistic Robotics}.
\newblock MIT Press, Cambridge, MA, 2005.

\bibitem[Wang et~al.(2024)Wang, Xie, Jiang, et~al.]{wang2023voyager}
Guanzhi Wang, Yuqi Xie, Yunfan Jiang, et~al.
\newblock Voyager: An open-ended embodied agent with large language models.
\newblock \emph{Transactions on Machine Learning Research}, 2024.

\bibitem[Wong et~al.(2013)Wong, Kaelbling, and Lozano-P{\'e}rez]{wong2013manipulation}
Lawson L.~S. Wong, Leslie~Pack Kaelbling, and Tom{\'a}s Lozano-P{\'e}rez.
\newblock Manipulation-based active search for occluded objects.
\newblock In \emph{IEEE International Conference on Robotics and Automation (ICRA)}, pages 2814--2819, 2013.
\newblock \doi{10.1109/ICRA.2013.6630966}.

\bibitem[Wu et~al.(2023)Wu, Antonova, Kan, Lepert, Zeng, Song, Bohg, Rusinkiewicz, and Funkhouser]{wu2023tidybot}
Jimmy Wu, Rika Antonova, Adam Kan, Marion Lepert, Andy Zeng, Shuran Song, Jeannette Bohg, Szymon Rusinkiewicz, and Thomas Funkhouser.
\newblock Tidybot: Personalized robot assistance with large language models.
\newblock \emph{Autonomous Robots}, 47\penalty0 (8):\penalty0 1087--1102, 2023.

\bibitem[Ye et~al.(2026)Ye, Shi, Liu, Wang, Cai, Shi, Gu, Cai, and Feng]{ye2026look}
Ziang Ye, Wentao Shi, Yuxin Liu, Yu~Wang, Zhengzhou Cai, Yaorui Shi, Qi~Gu, Xunliang Cai, and Fuli Feng.
\newblock Look before you leap: Autonomous exploration for llm agents.
\newblock \emph{arXiv preprint arXiv:2605.16143}, 2026.

\bibitem[Yokoyama et~al.(2024)Yokoyama, Ha, Batra, Wang, and Bucher]{yokoyama2024vlfm}
Naoki Yokoyama, Sehoon Ha, Dhruv Batra, Jiuguang Wang, and Bernadette Bucher.
\newblock {VLFM}: Vision-language frontier maps for zero-shot semantic navigation.
\newblock In \emph{IEEE International Conference on Robotics and Automation (ICRA)}, pages 42--48, 2024.
\newblock \doi{10.1109/ICRA57147.2024.10610712}.

\bibitem[Zhang et~al.(2026)Zhang, Ma, Fang, Li, Tang, Chen, Mi, and Wang]{zhang2026training}
Qifan Zhang, Dongyang Ma, Tianqing Fang, Jia Li, Jing Tang, Nuo Chen, Haitao Mi, and Yan Wang.
\newblock Training llm agents for spontaneous, reward-free self-evolution via world knowledge exploration.
\newblock \emph{arXiv preprint arXiv:2604.18131}, 2026.

\bibitem[Zhou et~al.(2023)Zhou, Zheng, Pryor, Shen, Jin, Getoor, and Wang]{zhou2023esc}
Kaiwen Zhou, Kaizhi Zheng, Connor Pryor, Yilin Shen, Hongxia Jin, Lise Getoor, and Xin~Eric Wang.
\newblock Esc: Exploration with soft commonsense constraints for zero-shot object navigation.
\newblock In \emph{International conference on machine learning}, pages 42829--42842. PMLR, 2023.

\bibitem[Zhou et~al.(2026)Zhou, Li, Liu, Yavuz, and Joty]{zhou2026just}
Yefan Zhou, Yang Li, Zeyu~Leo Liu, Semih Yavuz, and Shafiq Joty.
\newblock Just-in-time memory: Learning to curate task-adaptive memory for llm agents.
\newblock \emph{arXiv preprint arXiv:2609.27334}, 2026.

\end{thebibliography}
